\documentclass[journal=jctcce,manuscript=article,intlimits]{achemso}
\usepackage[table, xcdraw]{xcolor}
\usepackage{lipsum}
\usepackage{makecell}
\usepackage{tabu}

\usepackage{amsmath}
\usepackage[symbol]{footmisc}
\usepackage{float}
\usepackage[version=3]{mhchem} 
\usepackage{graphicx}
\usepackage{subcaption}
\usepackage{amssymb}
\usepackage{esint}
\usepackage{relsize} 
\usepackage[textsize=footnotesize,
            colorinlistoftodos]{todonotes} 
\usepackage{xcolor}
\usepackage{wrapfig}
\usepackage{appendix}
\usepackage[utf8]{inputenc}
\usepackage[super]{natbib}
\usepackage{achemso}
\usepackage{siunitx}
\usepackage{multirow}
\usepackage[percent]{overpic}
\usepackage{pifont}
\usepackage[dvipsnames, cmyk]{xcolor}
\usepackage{tcolorbox}
\usepackage{tabularx}

\tcbuselibrary{skins}

\NewTColorBox
    {notes}
    { m !O{} }  
    {
        before title*={<PUT ICON HERE>~},
        title={#1},
        coltitle=white,
        colframe=Violet,
        colback=Violet,
        coltext=white,
        #2
    }

\usepackage{tikz}
\usetikzlibrary{shapes.geometric, arrows}
\tikzstyle{startstop} = [rectangle, rounded corners, minimum width=3cm, minimum height=1cm,text centered, text width=3cm, draw=black, fill=red!30]
\tikzstyle{io} = [trapezium, trapezium left angle=70, trapezium right angle=110, minimum width=3cm, minimum height=1cm, text centered, text width=3cm, draw=black, fill=blue!30]
\tikzstyle{decision} = [diamond, minimum width=3cm, minimum height=1cm, text centered, text width=3cm, draw=black, fill=green!30]
\tikzstyle{arrow} = [thick,->,>=stealth]

\tikzstyle{process} = [rectangle, minimum width=3cm, minimum height=1cm, text centered, text width=3cm, draw=black, fill=orange!30]

\author{Julian Holland}
\affiliation[Fritz Haber Institute]
{Fritz Haber Institute of the Max Planck Society, 4-6 Faradayweg, Berlin, 14195, Germany}
\author{Juan Manuel Lombardi}
\affiliation[Fritz Haber Institute]
{Fritz Haber Institute of the Max Planck Society, 4-6 Faradayweg, Berlin, 14195, Germany}
\author{Chiara Panosetti}
\affiliation[Fritz Haber Institute]
{Fritz Haber Institute of the Max Planck Society, 4-6 Faradayweg, Berlin, 14195, Germany}
\email{panosetti@fhi.mpg.de}
\author{Karsten Reuter}
\affiliation[Fritz Haber Institute]
{Fritz Haber Institute of the Max Planck Society, 4-6 Faradayweg, Berlin, 14195, Germany}

\title{A Soft Hashing Algorithm for Computational Materials Science}

\usepackage{xr}
\usepackage{algorithm}
\usepackage{algpseudocode}
\makeatletter

\newcommand*{\addFileDependency}[1]{
\typeout{(#1)}
\@addtofilelist{#1}
\IfFileExists{#1}{}{\typeout{No file #1.}}
}\makeatother

\begin{document}
\newcommand{\alomancy}{\textsc{ALomancy}}

\section*{Abstract}
In the increasingly data-rich landscape of computational materials science research, new bottlenecks in material property elucidation have emerged stemming from data processing. Duplicate detection is often an essential data processing step for active learning, global optimization, and general PES exploration algorithms to ensure efficiency and functionality. Such duplication checks typically scale unfavorably with the number of structures, potentially taking longer to perform than data generation. Hashing-based methods, which have decoupled scaling from dataset size, circumvent this but are conventionally too rigid to reliably find duplicates. In this work, we present a multi hashing duplicate detection algorithm that can detect duplicate structures with arbitrarily similar, but distinct, global descriptors nearly instantly on datasets of practically any size. The uniqueness of the structure can be determined by an ensemble of hash functions associated with a set of Gaussian-perturbed global descriptors. We compare our duplicate detection algorithm against conventional distance matrix-based methods using new duplicate-detection benchmarks. Our algorithm is fast and reliable enough to provide meaningful insights into datasets previously inaccessible to regular techniques.
\section{Introduction}\label{sec:introduction}
Machine-learned inter-atomic potentials (MLIPs) have enabled researchers to finally realize the promise of even the most audacious potential energy surface (PES) exploration algorithms to an arbitrary level of accuracy due to the speed-up in energy evaluations. Nested sampling, a computationally intensive approach often requiring \(>10^8\) energy evaluations per run, has recently been coupled with MLIPs\cite{fletcher_optimal_2025,riccius_finite-temperature_2026}. Similarly, ultra-fast multiple linear regression methods were used to energetically evaluate a database of over \(2\times10^8\) disordered crystal structures to identify low-energy candidates.\cite{holland_workflow_2023} The ability of researchers to perform this volume of energetic evaluations coupled with the increasing automation of PES algorithms\cite{liu_automated_2025} has made large datasets a mainstay of modern computational chemistry research. These large datasets present a computational processing and memory challenge, particularly for algorithms that require on-the-fly information retrieval. 

Identifying structure similarity is a crucial component of many PES exploration algorithms. Global optimization\cite{holland_asynchronous_2024, donaldson_genetic_2024, christiansen_atomistic_2022, lv_particle-swarm_2012}, active learning for MLIPs\cite{karabin_entropy-maximization_2020, stocker_machine_2020, timmermann_data-efficient_2021}, exhaustive structural searches\cite{holland_workflow_2023, hinuma_hashing_2024}, and structure discovery algorithms\cite{valle_crystal_2010, yang_data-mined_2013, xiao_invertible_2023, xu_cloud_2025} all require the ability to identify similar atomic structures. For example, global optimization methods can get trapped at local minima if the pool of structures they draw from is saturated with similar structures\cite{holland_asynchronous_2024, lombardi_ezga_2026, lombardi_ezga_2027, bauer_systematic_2022}. Similarly, active learning algorithms can save computational time by selecting structure candidates with maximum uniqueness to add to the training set.\cite{timmermann_data-efficient_2021, kulichenko_uncertainty-driven_2023, karabin_entropy-maximization_2020, stocker_machine_2020} 

Modern implementations of these algorithms often contain such enhancements. We have collected examples of algorithms using similarity checks to enhance algorithmic performance in the literature and present them in table~S1. However, as datasets become larger, similarity checks can become more computationally intensive than the  MLIP  energy evaluations.\cite{lonie_identifying_2012} This moves the structure production bottleneck away from the energetic evaluation to the similarity check. Typical similarity checking methods most commonly involve building a matrix of distances between global descriptors.\cite{holland_asynchronous_2024, holland_workflow_2023, karabin_entropy-maximization_2020, timmermann_data-efficient_2021, stocker_machine_2020, de_comparing_2016, mavracic_similarity_2018, cheng_mapping_2020, lv_particle-swarm_2012, widdowson_average_2022, valle_crystal_2010} The construction of the distance matrix (DM) scales \(\mathcal{O}(n^2)\) with the number of global descriptors.\cite{lonie_identifying_2012} This can be somewhat mitigated by storing the DM and only adding new columns for additional structures, leading to \(\mathcal{O}(n)\) scaling. However, both approaches require the storage of large matrices that can quickly exceed the RAM available even on a high performance computer (HPC).

Efforts have been made to reduce the number of comparisons required per similarity check. \citeauthor{zhu_fingerprint_2016}\cite{zhu_fingerprint_2016} achieve this by bounding the space in which the check is performed to an energy band about the candidate structure. The major drawback to this methodology is that it requires an energy evaluation of the candidate structure prior to its similarity assignment. Should the candidate structure turn out to be too similar to be useful, the energy evaluation is redundant, and the algorithm’s efficiency is reduced. Parallelization is an alternative approach to circumvent scaling issues by comparing subsets of the DM. However, parallelizing the algorithm only reduces the problem by a factor of the parallelizations possible, which, even with large HPC clusters, could be insufficient to process the size of datasets currently being generated. 

In light of the limitations of DM methods, the field has developed hashing-based methods.\cite{christiansen_atomistic_2022, hinuma_hashing_2024, siron_lemat-bulk_2025}. These methods enable a near-instant, \(\mathcal{O}(1)\)- scaling determination of the presence of an identical structure. The primary difference between these hashing methods is their choice of structure representation, hereafter referred to as the global descriptor. We use `global' to distinguish this type of descriptor from that of a `local' descriptor commonly used in MLIP training. 
\citeauthor{christiansen_atomistic_2022}\cite{christiansen_atomistic_2022} use the eigenvalues of a Laplacian matrix derived from nearest neighbor lists, \citeauthor{hinuma_hashing_2024}\cite{hinuma_hashing_2024} use two digests based on local interatomic charges and distances, and \citeauthor{siron_lemat-bulk_2025}\cite{siron_lemat-bulk_2025} use an effective coordination number estimate and crystallographic data. These global descriptors are then hashed, and the ensuing collisions are detected and attributed to matching structures. 

These implementations all use a single hash to embed their structure representation. This can be problematic due to the avalanche effect, where similar but distinct inputs lead to wildly different outputs. This means the descriptors cannot be encoded to an arbitrarily accurate level with a single hash function unless the search space is restricted to quantized and predictable values, like crystal lattice sites, that are guaranteed to be repeatable\cite{hinuma_hashing_2024, holland_workflow_2023} or a discretized unit cell smaller than the atomic radii\cite{fang_movable_2002}. This can often limit the use cases for such a method or require impractically large data storage. Furthermore, the output of a single hash method is inherently binary: similar or not similar. As such, they are by construction unable to describe `how unique' a new structure is. We also note that the above methods are unable to accept alternative global descriptors, and users are restricted to using whatever has been packaged with their hashing method. Yet, there is no global descriptor that is universally applicable to all structure types, and user needs \cite{zhu_fingerprint_2016, xu_cloud_2025, yang_data-mined_2013, meyer_reverse_2025, xiao_invertible_2023, s_nair_interpretable_2025, bartok_representing_2013}, and therefore this restriction can limit the applicability of these methods.

Thus, there is a clear gap in the computational materials science literature for a duplicate detection algorithm (DDA) that can scale to large datasets, provide a measure of distance that is not just a binary unique/not-unique, be robust to structural noise, and be modular, allowing the user to choose their own global descriptor.

Outside of materials science, computational molecular chemistry has been grappling with similar issues, specifically in the context of large molecular database curation.\cite{wang_pubchem_2009, ruddigkeit_enumeration_2012} The scale of these databases, along with the importance of evaluating their relative `closeness' (for bioactivity among other reasons), has necessitated the use of hashing-based algorithms that can handle a reasonable amount of noise and provide a means to evaluate the similarity between structures. \citeauthor{probst_probabilistic_2018}\cite{probst_probabilistic_2018} found one such solution by using a combination of the \textsc{MinHash} and locality sensitive hashing (LSH) algorithms\cite{ charikar_similarity_2002,broder_min-wise_1998}. \textsc{MinHash} is an algorithm to embed a string using multiple hash functions, and LSH uses multiple hash functions to detect the similarity of two structures proportional to the number of clashes that occur. The algorithm we present in this paper uses a similar methodology.

We summarize the current state of the literature in table~\ref{tab:summary_requirments}. 
\begin{table}[H]
    \caption{Collection of duplicate detection algorithm (DDA) types. For each DDA we predict a scaling law (actual implementations in the respective codes will likely vary) for the construction of the distance matrix/hash array and the cost of adding to the distance matrix/hash addition, the ability to give a similarity estimate (not just a binary same or not same), whether small fluctuations to input data of the global descriptor can be tolerated, and whether this algorithm has been applied to atomistic materials before. A full breakdown of how we assigned each paper to the respective categories can be found in section~S1, some papers' DDAs were too different to properly categorize (\citenum{zhu_fingerprint_2016, donaldson_genetic_2024, therrien_matching_2020, mighell_lattice_2002} ), they are instead included in the full table~S1.}
    \label{tab:summary_requirments}
    \centering
    \renewcommand{\arraystretch}{1.5}
    \small
    \begin{tabularx}{\textwidth}{>{\centering\arraybackslash}X|>{\centering\arraybackslash}X|>{\centering\arraybackslash}X|>{\centering\arraybackslash}X|>{\centering\arraybackslash}X}
    \centering
        \textbf{Method} & \textbf{Construction/ Addition scaling with dataset size} &  \textbf{Non-Binary Assignment} & \textbf{Robust to Noise} & \textbf{Proven for materials} \\
        \hline
        Distance matrix\cite{lv_particle-swarm_2012, holland_asynchronous_2024, de_comparing_2016, mavracic_similarity_2018, cheng_mapping_2020, karabin_entropy-maximization_2020, stocker_machine_2020, timmermann_data-efficient_2021, holland_workflow_2023, lonie_identifying_2012, widdowson_average_2022, valle_crystal_2010} & \(\mathcal{O}(n^2)\)/\(\mathcal{O}(n)\) & Inter-entry distances & \ding{51} & \ding{51}\\
        Single hash\cite{siron_lemat-bulk_2025, hinuma_hashing_2024, ongari_data-driven_2022, christiansen_atomistic_2022} & \(\mathcal{O}(n)\)/\(\mathcal{O}(n^0)\) & \ding{55} & \ding{55} & \ding{51}\\
        Multi Hashing (This Paper) & \(\mathcal{O}(n)\)/\(\mathcal{O}(n^0)\)& General uniqueness & \ding{51}& This Work\\
        \hline

    \end{tabularx}
\end{table}

The primary difference between our algorithm and the one applied by \citeauthor{probst_probabilistic_2018}\cite{probst_probabilistic_2018} is that our primary application is to global descriptors, which may have non-adjacent feature coupling (e.g. due to the way the descriptor is created the 4th and 160th components may be closely related to one another). We therefore do not include the `locality' component, and opt to manipulate the entire input vector as a single entity. This saves time by reducing the number of hashes to compute while keeping the overall method general to global descriptors.

\begin{figure}
    \includegraphics[width=0.95\linewidth]{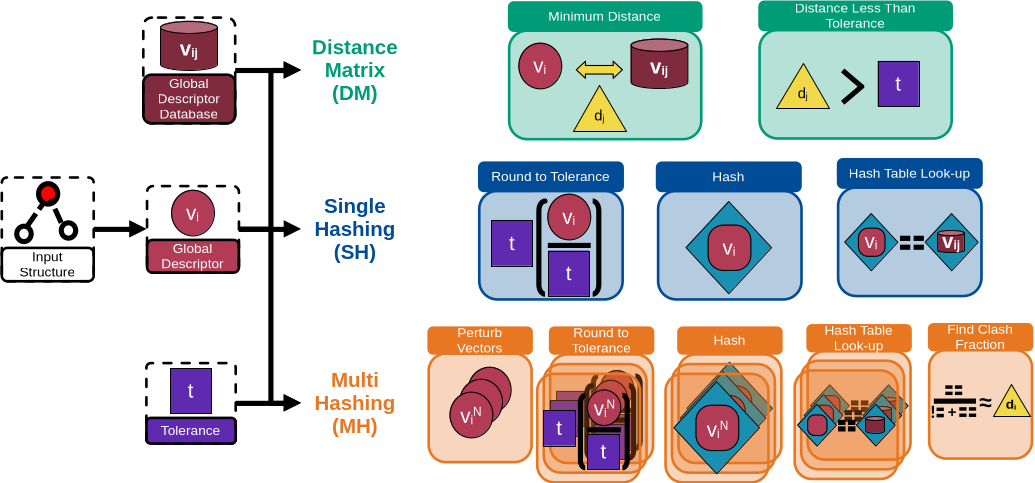}
    \caption{Cartoon demonstrating the common duplicate detection algorithms and our new algorithm Multi Hashing. Each path demonstrates how a global descriptors relative uniqueness is evaluated against a database of global descriptor. \(\mathbf{v_{ij}}\) is the database of global descriptors, \(v_i\) is the candidate global descriptor vector, \(t\) is the tolerance of the DDA, \(d_i\) is the distance of the descriptor from the dataset, and \(N\) is the number of perturbed versions of the candidate we create which corrsesponds to the hash vector length.}
    \label{fig:dda_comparison}
\end{figure}

To this end, we present a multi hashing-based methodology where the time to evaluate similarity scales independently of dataset size, is as robust as DM methods over a range of dataset noise, and has the flexibility to handle any vectorizable input, thereby ensuring modularity: Multi Hash (MH). We highlight the primary difference between the methods in figure~\ref{fig:dda_comparison}.

\citeauthor{siron_lemat-bulk_2025}\cite{siron_lemat-bulk_2025} were able to demonstrate how different DDAs (with different global descriptors) reacted to small perturbations in atomic positions, thereby finding a sensitivity measure. To evaluate the robustness of our method, we develop this idea further into a full suite of benchmarking checks that can objectively evaluate the clustering capability of any combined DDA and global descriptor. We use DM methods as our ground truth and primary comparator. These benchmarks have far-reaching applications as they could just as easily be applied to global descriptors, a subject for future work. We also demonstrate MH's \(\mathcal{O}(1)\) scaling with database size in figure~\ref{fig:timings_and_memory}.

Finally, we apply our algorithm to several real, large datasets to demonstrate our capability of effectively processing and finding meaningful information, such as similarity, from previously inaccessibly large data.

\section{Methodology}\label{sec:methodology}

\subsection{Global Descriptors}\label{sec:gds}
Global descriptors are representations of atomic structures that seek to convey as much relevant information about the structure in a condensed and uniform manner. 

In this paper, to demonstrate the modularity of our DDA, we use three different global descriptors. 

\begin{enumerate}
\item Mean smooth overlap of atomic positions (\textsc{GlobalSOAP}): This method takes an average of local chemical environment descriptors\cite{de_comparing_2016}
\item Many Body Tensor Representation (MBTR): A general-purpose global descriptor based on the Coulomb matrix with elemental stratification
\item Atomic Distance Vector (ADV): Our simple, custom descriptor that is particularly suited to monoelemental structures. It is essentially a sorted, normalized atomic DM. The workflow of ADV's construction is shown in algorithm~S1.
\end{enumerate}

The individual settings for each of these descriptors are given in section~S2.2. 

\subsection{Duplicate Detection Algorithms}\label{sec:ddas}
In this work, we compare three types of DDA and outline how each works below.

\paragraph{Distance Matrix} methods construct a distance matrix between global descriptor vectors.\cite{gordon_constructing_1990} This is by far the most popular atomic structure similarity checking method in the literature (c.f. table~S1). The version of this type of DDA we use is shown in algorithm~S2. In short, a DM is constructed by measuring the pairwise distances between all global descriptor vectors. We then choose a tolerance distance threshold under which any two structures are considered duplicates. This method, to be efficient, typically involves the storage of the DM, and to add a new structure, all distances between the new structure and the prior structures must be calculated first.

\paragraph{Single Hashing} (SH) encodes the incoming global descriptor as a hash which is stored in a lookup table with its memory address associated with its value. Because the address is associated with the value, it is very fast to check if that address is occupied or not and therefore whether the incoming global descriptor is unique or not. However, due to the avalanche effect in hashing, even slight differences in the input global descriptor will result in an entirely different hash. For this reason hashing based methods need to tune the precision with which they record results, typically through rounding the vectors to a given tolerance value. This essentially limits the global descriptors to a number of buckets, making it more likely to get a clash. But due to the rounding, the method is sensitive to rounding errors where a small change leads to the movement into a different bucket and therefore a different hash. The likelihood of this occurring increases with the length of the global descriptor. 

\paragraph{Multi Hashing} The MH algorithm works by taking a preselected sample of points from a normal distribution and multiplying the input global descriptor vector by each of these points. The resulting array of vectors is then discretized to the nearest tolerance point and then hashed. This produces a vector of hashes. By applying the same normal selection of points for a given tolerance, one can directly compare the similarities of two structures by the proportion of hash clashes that occur.  The probability of a hash clash occurring can be directly related to the Euclidean distance (c.f. section~S4). We outline the approach in full detail in algorithm~S3. It should be noted that this method does not recover the full DM, but instead just the relative distance of this vector from all other vectors in the dataset. The benefit of this is that we now have \(\mathcal{O}(1)\) scaling for checking/adding to the dataset just like SH. We can recover an approximate DM with this method by counting the matching hashes between two vectors, the construction of which still scales as \(\mathcal{O}(n^2)\) but is significantly quicker than computing the pairwise Euclidean distance explicitly as with the DM method.

\subsection{Tuning the Tolerance}\label{sec:tuning}
All DDA types we use in this paper have tolerance values that allow us to tune the strictness of the uniqueness criteria. In hashing-based algorithms, like SH and MH, this method determines the fidelity of the discretization of the global descriptor, whereas for DM it is the distance value below which structures are considered the same. Regardless of implementation, a smaller tolerance value leads to tighter duplicate checking, i.e., structures will need to be more similar to be considered duplicates, and larger tolerance values will lead to looser duplicate checking. There is no good `one-size-fits-all' approach here, as different structure types, global descriptors, and use cases will require different duplicate detection strictness and therefore different tolerance values.

For this reason, the tolerance value needs to be tuned for a given system. If the number of desired unique structures in a dataset is known prior to performing the duplicate check, then finding an appropriate tolerance value is trivial. One can just repeatedly run the DDA with varying tolerance values until the right result is returned. However, the number of desired unique structures is often not known. 

We demonstrate two methods of addressing this problem. One looks at the relative distributions in a dataset's `sameness' and locates areas of stability in tolerance level and unique structures. We call this natural tolerance plateau probe (NTPP). The other generates noisy versions of known unique structures from the current data at varying noise levels and tunes the DDA so that the perturbed vectors are registered as duplicates. We call this method perturbed dataset recovery (PDR). We give the exact processes for both methods in section~S5.1 and section~S5.2, respectively.

We use NTPP when we have clear delineations of relative uniqueness in a dataset, for example, when there are near-exact copies present in an otherwise normally distributed dataset (c.f. section~\ref{sec:cvii}). We use PDR when we have a dataset that is more normally distributed, and the tolerance choice is more arbitrary based on the user's needs.

\section{Benchmarks}

In this section, we benchmark the ability to detect the transition points from unique to duplicate, the ability to detect unique structures in a non-uniform distribution of similarity, and finally the timings and memory scaling associated with each of the DDAs with different global descriptors. 

\begin{figure}[H]
    \centering
    \includegraphics[width=0.95\linewidth]{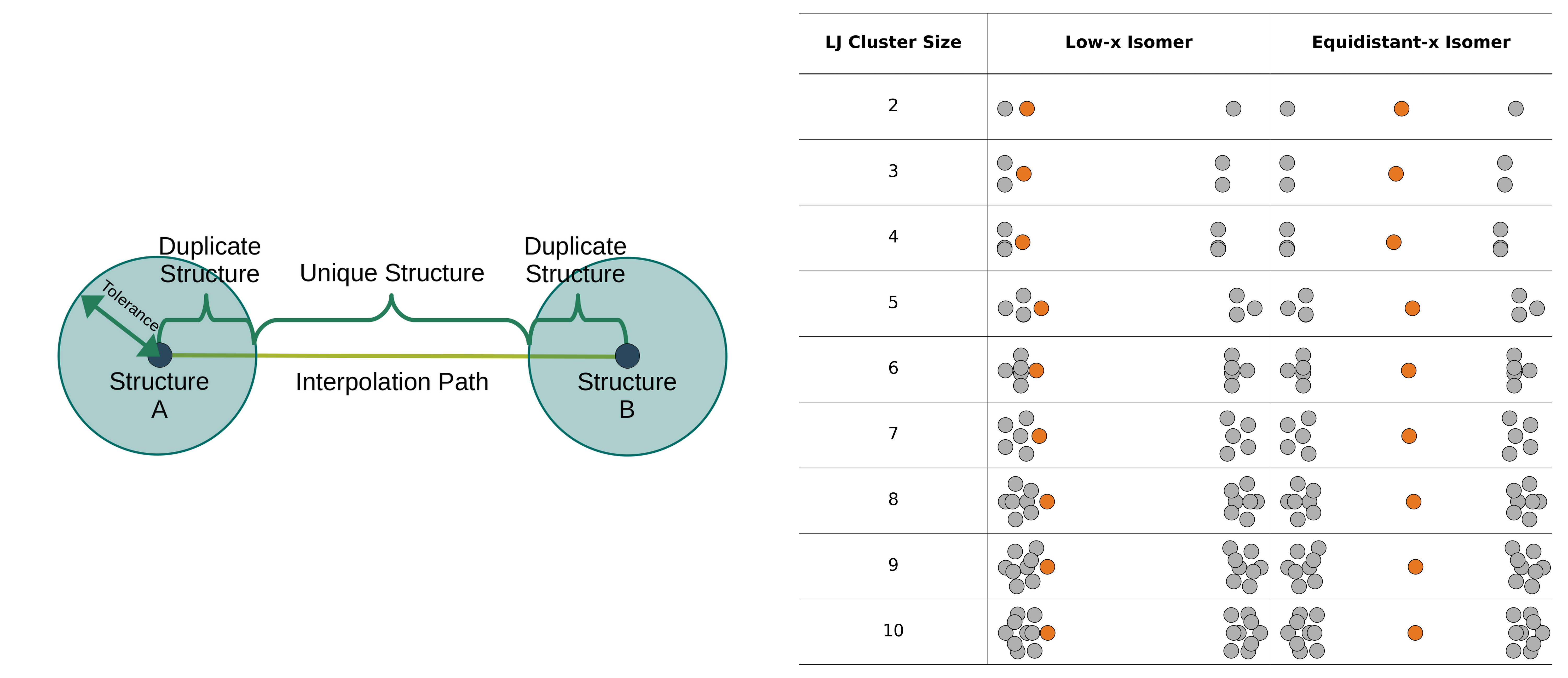}
    \caption{(left) Depiction of the transition point accuracy benchmark. Structures A and B are two distinct atomic structures connected by a geometric transformation of their coordinates. The circles surrounding these points represent the radii proportional to the tolerance value of the DDA. They effectively represent the volume in which a DDA should consider an equivalency to the original structure. Outside of these spheres, a DDA should classify these structures as unique. (right) The low-x isomer and equidistant-x isomer for LJ clusters 2 to 10 used in the transition point accuracy benchmark. The orange atom is the one that is moved to interpolate between both isomers.}
    \label{fig:lj_lxi_exi}
\end{figure}

It is important to reliably know at what point a structure becomes a duplicate of another structure in the dataset. Researchers need to have confidence that the unique/duplicate classification occurs at the point they specify. To assess this, we interpolate between two unique minima. For this, we use two Lennard-Jones global minimum clusters and move an atom from one LJ cluster (the low-x isomer) to the center of both (the equidistant-x isomer) shown in figure~\ref{fig:lj_lxi_exi}.  

\begin{figure}[H]
    \centering
    \includegraphics[width=0.95\linewidth]{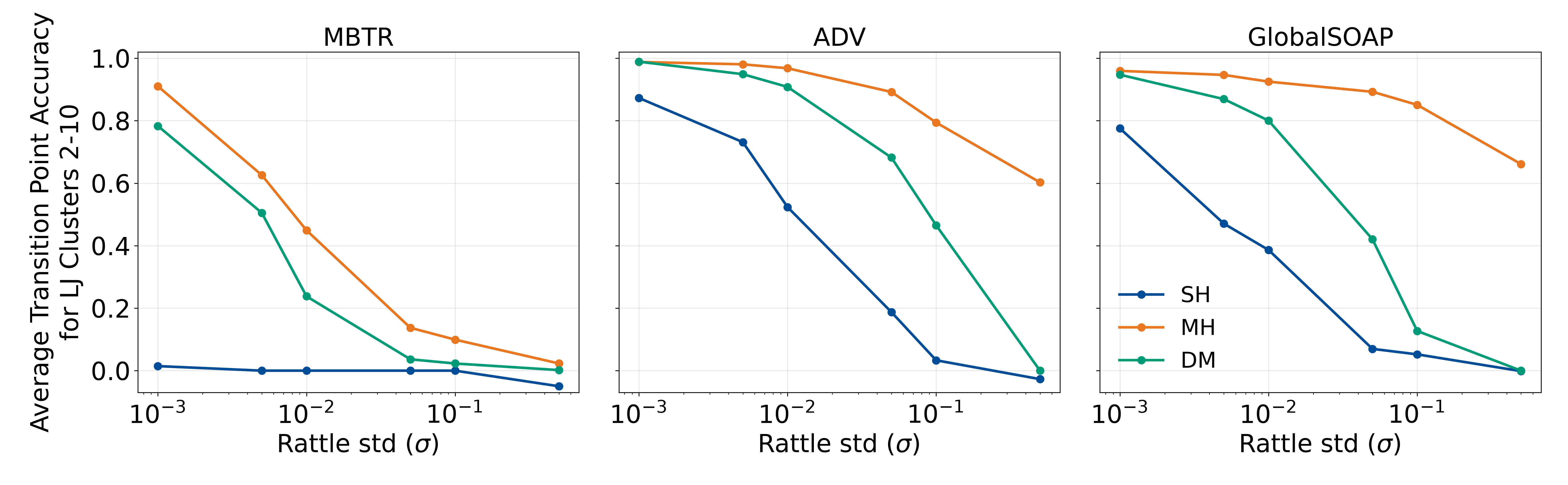}
    \caption{Average score of the transition point accuracy benchmark for Lennard-Jones clusters 2-10 for the MBTR, ADV and \textsc{GlobalSOAP} descriptors and the SH, MH, and DM DDAs.
    }
    \label{fig:cumulative_q2gi}
\end{figure}

We then tune the tolerance value for each DDA, global descriptor, and rattle standard deviation by using PDR (section~S5.2) to select the smallest tolerance value that gives two separate structures in total. The structure is then interpolated from the low-x isomer to the equidistant-x isomer, and the interpolated structures are checked for their uniqueness. Each combination receives a score (equation~4) based on how well it can detect the transition point from unique to non-unique. We show the results in figure~\ref{fig:cumulative_q2gi}. A full breakdown is provided in section~S6. 

We find that MH and DM are comparable in score for low deviations, and both outperform SH. For higher standard deviations, MH outperforms DM. Regardless, the MH and DM methods are both robust to small amounts of noise when these algorithms are likely to be applied and outperform SH in all cases.

\begin{figure}[H]
    \centering
    \includegraphics[width=0.95\linewidth]{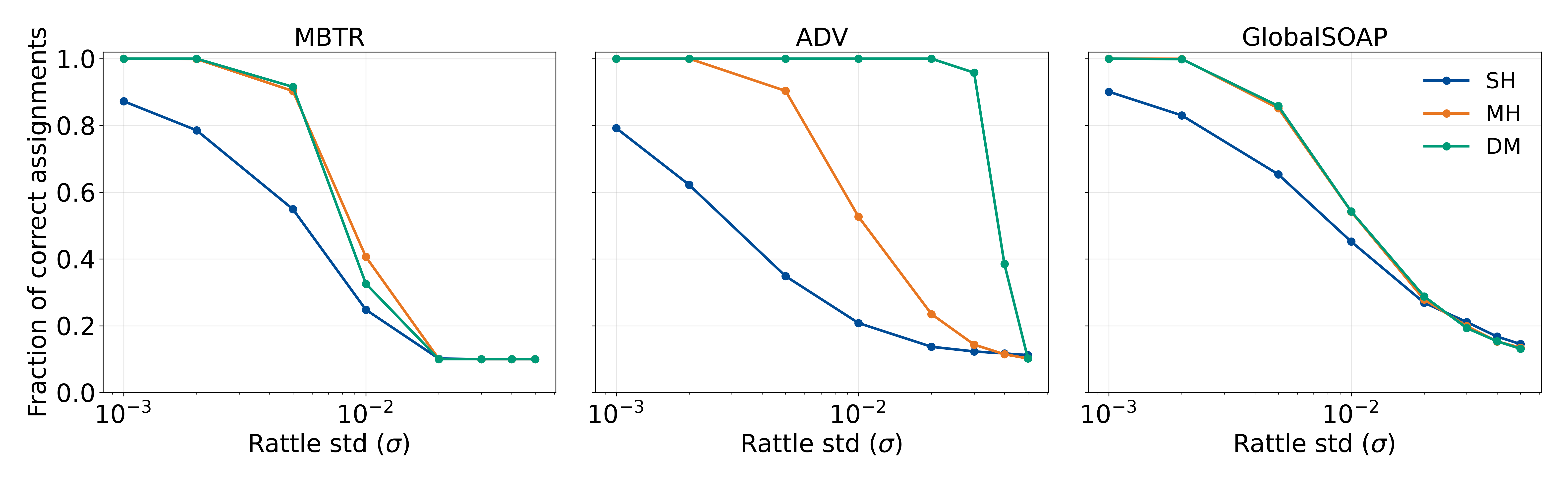}
    \caption{\(Q_{LJ38}\) scores for the SH (blue), MH (orange), and DM (green) DDAs using the ADV, MBTR, and \textsc{GlobalSOAP} global descriptors. The tolerance was set so that a  dataset containing only the original structures would label them all as unique, the maximum value that allows this was chosen.}
    \label{fig:lj38_benchmark}
\end{figure}

For the next benchmark, we probe the performance for a non-uniform distribution of similarity. We use the 38-atom Lennard-Jones cluster, which has known unique minima. We take the 100 lowest known minima and tune a tolerance value to the highest value that keeps all structures unique. Then we create 20 perturbed copies of each structure. We randomly remove 10 structures from the original minima dataset and then perform uniqueness checks for the perturbed structures. We make a confusion matrix for each combination of DDA and global descriptor, where true positives indicate correct assignment of the perturbed structure to its original structure, true negatives indicate correct non-assignment (i.e., where the perturbed structures have no original because they have been removed), false positives indicate incorrect assignment, and false negatives indicate incorrect non-assignment. We then plot the fraction of true positives and true negatives (equation~6) under increasingly large standard deviations in figure~\ref{fig:lj38_benchmark}.

We find that all methods recover essentially all true negative results, i.e., the fraction never drops below 0.1. For low standard deviations, MH and DM are comparable in performance, and both outperform SH. For higher values in ADV, DM outperforms MH. This may be due to the true Euclidean distance being able to differentiate better between structures at larger ranges of similarity for a given tuning. MBTR and \textsc{GlobalSOAP} are `averages' of what is happening locally and would likely not have as large a spread in their global descriptor values. We discuss this further in section~S7.

\begin{figure}
    \centering
    \includegraphics[width=0.9\linewidth]{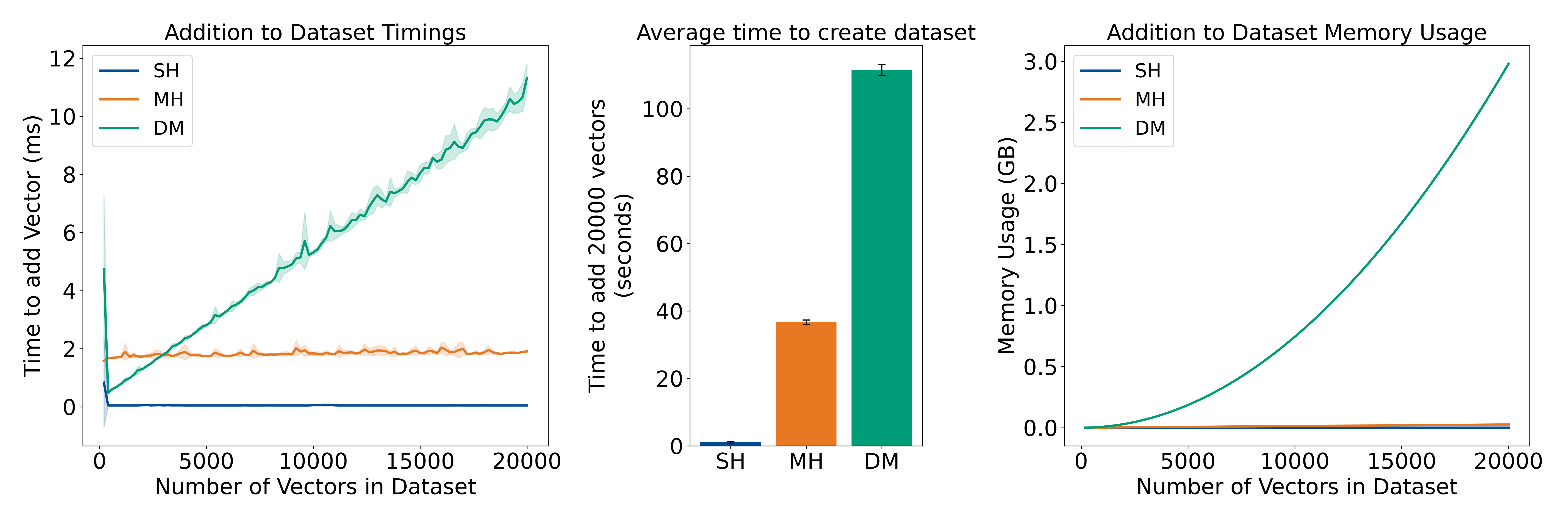}
    \caption{Time to add a global descriptor vector to the dataset (left), the total time it takes to construct the full dataset (middle), and the memory required to store the distance matrix or the hash table for each (right). This process was done by assigning global descriptors to randomized atomic structures in the dataset. We take the average time to repeat this process for 200 structure steps. We repeat this process 5 times with different random seeds for the structure generation to get a standard deviation shown by the filled area in the plots. For DM, the memory shown is the filled part of the \textsf{numpy} array distance matrix; in practice, this is constantly reserved at the user-determined maximum level.}
    \label{fig:timings_and_memory}
\end{figure}

Finally, in figure~\ref{fig:timings_and_memory} we demonstrate the scaling of time to add a new structure to a dataset with increasing dataset size.  We also show the memory requirements for each method. 

We show that MH and SH scale independently of dataset size, whereas DM scales linearly with dataset size. We see that the crossover point for MH and DM occurs before 5000 structures and the time to add a new structure to the dataset or check for the uniqueness of a structure at 20000 structures is over 6 times as long for DM as for MH. The memory requirements for DM scale quadratically with dataset size, whereas MH and SH scale linearly.

\begin{figure}[H]
    \centering
    \includegraphics[width=0.9\linewidth]{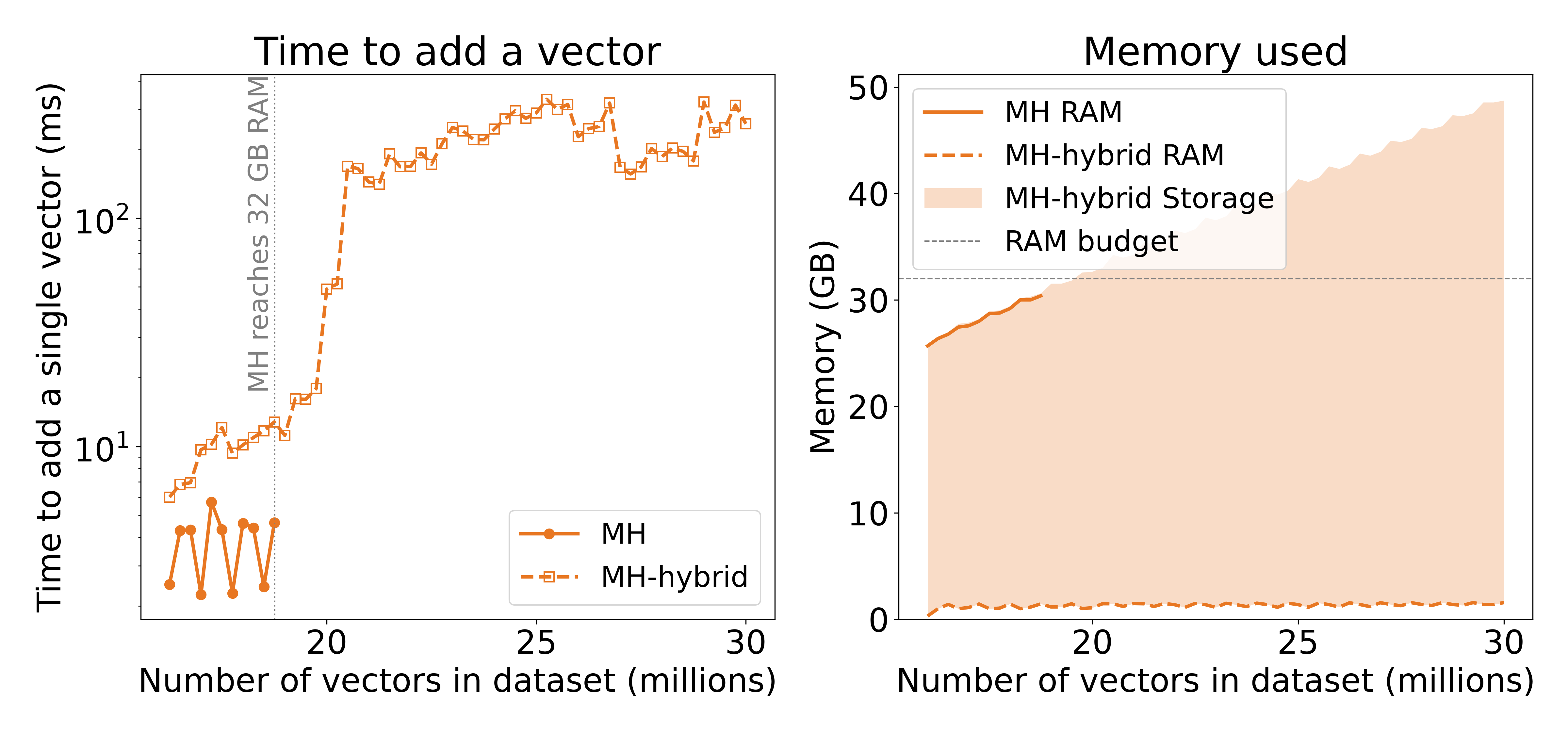}
    \caption{(left) time to add a global descriptor vector to the dataset at large scales. (right) memory usage for the same. MH-hybrid's total RAM and storage requirements are shown. MH stops at around 18.8 million structures as it runs out of RAM. }
    \label{fig:big_hash}
\end{figure}

We also demonstrate that MH can be used for truly large datasets with little loss in timing performance in figure~\ref{fig:big_hash}. However, we also show that the linear scaling of the memory requirements for MH will eventually reach a limit depending on the amount of RAM available. By reformulating the MH algorithm (MH-hybrid), we can reduce the RAM requirements to a growing index that calls upon the correct section of storage to query instead of the exact address in RAM. This does reduce the \(\mathcal{O}(1)\) scaling of MH for \(\mathcal{O}(\log{n})\) scaling but allows for much larger datasets to be handled (section~S9).

With 32 GB of RAM, MH can store and reliably assess the uniqueness of 18.8 million structures. We see that each addition to the dataset averages under 12 milliseconds. For MH-hybrid, this is longer, and as we need to move more of the dataset into storage, the time to query the dataset increased to over 100 milliseconds. However, the RAM memory is much more stable in MH-hybrid (increasing only 8 B per structure) and we calculate can handle up to approximately 3.8 billion structures (6 TB of storage) with this RAM allocation.

\section{Application}\label{sec:application}
To demonstrate the utility of our MH DDA, we use it with real datasets to evaluate key properties of their contents.

\subsection{Carbon-VII}\label{sec:cvii}
Inspired by \citeauthor{martirossyan_all_2025}, we demonstrate MH's ability to find duplicates on a dataset with known duplicate structures\cite{martirossyan_all_2025}. \citeauthor{pickard_airss_2020} published a dataset of approximately 11K carbon structures labeled C-VII.\cite{pickard_airss_2020} Unfortunately, due to insufficiently strict tolerances used in  \textsc{pymatgen}'s structure matching\cite {ong_python_2013},\cite{ong_python_2013}, some duplicate structures made it into the dataset, thereby making this an ideal test case for our DDAs.

\begin{figure}[H]
    \centering
    \includegraphics[width=1\linewidth]{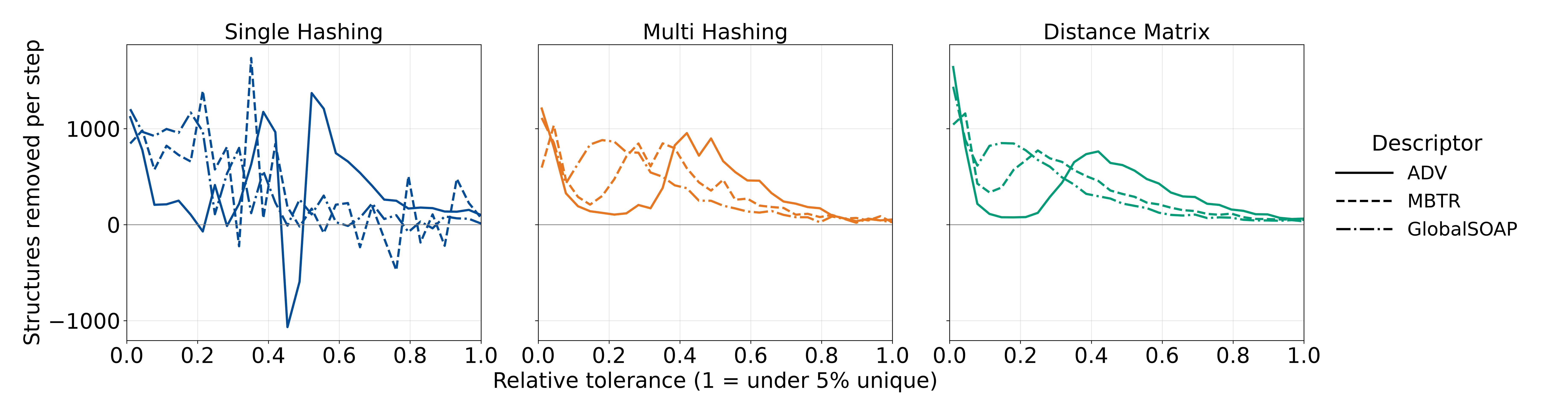}
    \caption{Number of structures eliminated using deduplication with a changing tolerance value for the single hashing (SH), multi hashing (MH), and distance matrix (DM) duplicate detection algorithms (DDAs) for the ADV, MBTR, and \textsc{GlobalSOAP} global descriptors. The tolerances used were from 0 to the value that returns approximately 5\% of the total number of structures. The range of these tolerance values was normalized so that they can be directly compared.}
    \label{fig:cvii-probe}
\end{figure}

To determine if there are likely duplicates, we can perform an NTPP (c.f. section~S5.1). By scanning through various tolerance values and counting the number of duplicates identified, we can then observe the distribution of how similar global descriptors are. Peaks in this plot indicate regions of equivalent similarity. If a peak occurs at a very low tolerance value, this means that there are a significant number of global descriptors that are very similar to one another. We ensure all global descriptors have the same number of dimensions (128) to make the results comparable. We then plot the number of structures eliminated as a function of tolerance in figure~\ref{fig:cvii-probe}. We found in this case that MH was around three times faster than DM, taking only 20 seconds to perform the full sweep of tolerance values. 

We observe in all cases a large peak at a very low tolerance value. This corresponds to structures being eliminated at very tight thresholds, meaning that they have very high similarity and, for most purposes, can be considered duplicates\cite{martirossyan_all_2025}. The SH appears to be too noisy to interpret much detail beyond the initial duplicate spike. However, the MH and DM probes show a consistent second peak for all global descriptors. This peak is much broader and likely corresponds to a typical dissimilarity distribution i.e., where the most structures are equally dissimilar from one another. 

A conventional desire for users is to be able to eliminate the duplicate structures while retaining the structures in the typical dissimilarity distribution. The ADV descriptor for MH and DM appears to have the best separation between the two peaks and would likely be the most appropriate choice for this dataset.

\subsection{Methane}
Our method can be used to supplement large datasets with new structures that are meaningfully different from the existing structures. Due to the \(\mathcal{O}(1)\) scaling of our method to check a dataset, we can process datasets that were previously inaccessible due to their size.

\citeauthor{pozdnyakov_randomly-displaced_2020} published a dataset of 7.7 million \ce{CH4} configurations.\cite{pozdnyakov_randomly-displaced_2020} The C atom is always centered, and H atoms are randomly placed inside a 3 \AA{} radius. No atom can be within 0.5 \AA{} of another atom. The purpose of this dataset is to benchmark the smoothness/completeness of an MLIP in this domain as well as provide a rigorous dataset of out-of-equilibrium structures for use in the training of foundation models. 

We can determine the relative uniqueness of any new candidate geometry compared to the entire dataset. With the MH DDA, this can be achieved rapidly. We trial 20 million randomly generated structures in just over 100 minutes, using 8 MPI threads on a 64-core Intel Xeon Platinum 8360Y CPU, including the time to compute the global descriptors. We then rank them based on their relative uniqueness. The full hash table can be stored in well under our system limit of 32 GB of RAM. For comparison, we calculate the expected time using DM to be approximately 2.5 years (assuming the same scaling we observe in figure~\ref{fig:timings_and_memory}, and that one had already constructed the distance matrix for the dataset) and the memory requirement to be approximately 474 TB of RAM (half that if stored efficiently).

\begin{figure}[H]
    \centering
    \includegraphics[width=1\linewidth]{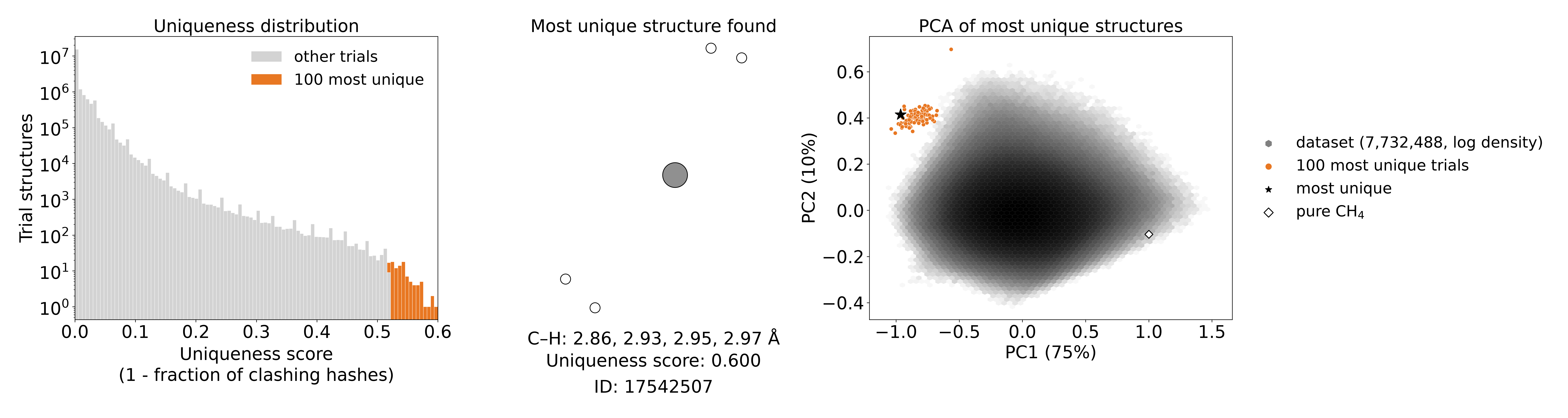}
    \caption{(left) The distribution of the relative uniqueness of the 20 million randomly generated trial structures, with the 100 most unique structures highlighted in orange. (middle) The most unique structure found: carbon is gray and hydrogen atoms are white; and (right) a PCA representation of a 64-dimensional ADV global descriptor in 60x60 hexagonal buckets. The darkness indicates the population density, and the orange points are the 100 most unique trial structures.}
    \label{fig:methane_res}
\end{figure}

For all structures, we use the ADV descriptor with 64 dimensions. In figure~\ref{fig:methane_res}, we show the distribution of our trial structures' uniqueness, the atomic representation of the most unique structure, and where the most unique structures appear when plotting the global descriptors using principal component analysis (PCA). We set our tolerance using NTPP and select the loosest tolerance value of the first plateau, which corresponds to the minimum value at which structures may be considered duplicates in the dataset.

We observe, unsurprisingly, that the most unique structure occurs with the H atoms close to the limit of the sphere, where the bounded configuration space is the largest. The structure itself is nonsensical, but given that the construction of this dataset is for benchmarking purposes, it is significant that we can find significantly unique structures.

\begin{figure}[H]
    \includegraphics[width=1\linewidth]{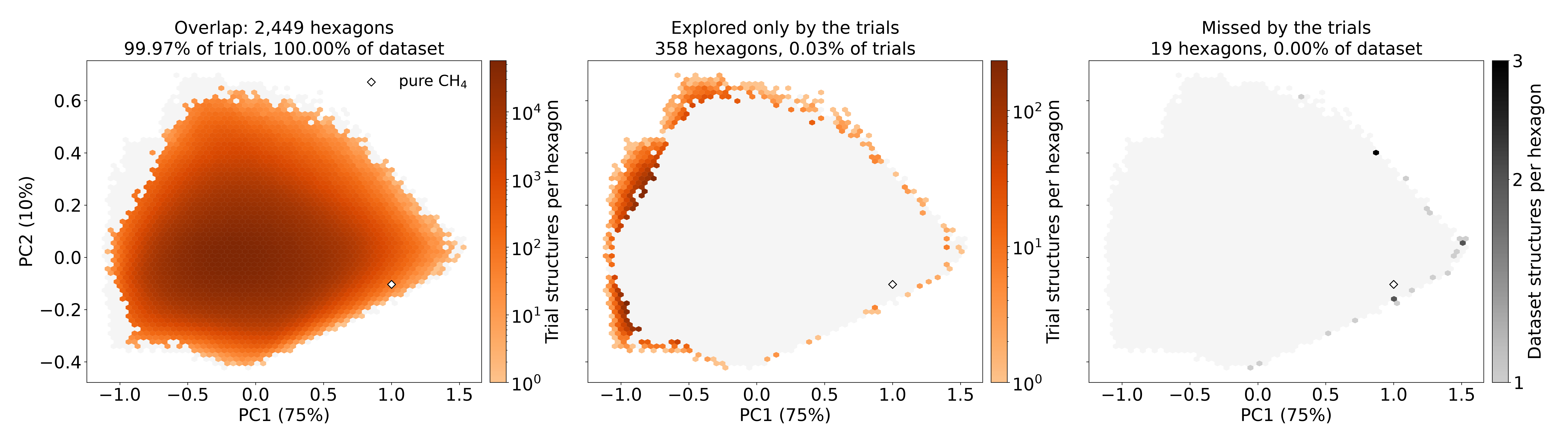}
    \caption{Each panel shows the PCA representation of the 64-dimensional ADV global descriptors of the \ce{CH4} structures, with the overlap between the trial and dataset structures (left), exclusively trial (middle), and exclusively dataset (right) structures.}
    \label{fig:methane_pca_overlap}
\end{figure}

The vast majority of the trial structure distribution is very similar to the existing database, with over \(10^7\) structures being considered exact matches. We show the overlap, the exclusively trial, and the exclusively dataset structures in figure~\ref{fig:methane_pca_overlap}

In the PCA representation, the original dataset occupies 2468 bins; the trial structures capture all but 13 of these and, in addition, find 358 new bins, indicating that significant improvements could be made to the dataset's PES coverage. Furthermore, we highlight that these structures were found without running a single energy evaluation.

\begin{figure}[H]
    \includegraphics[width=1\linewidth]{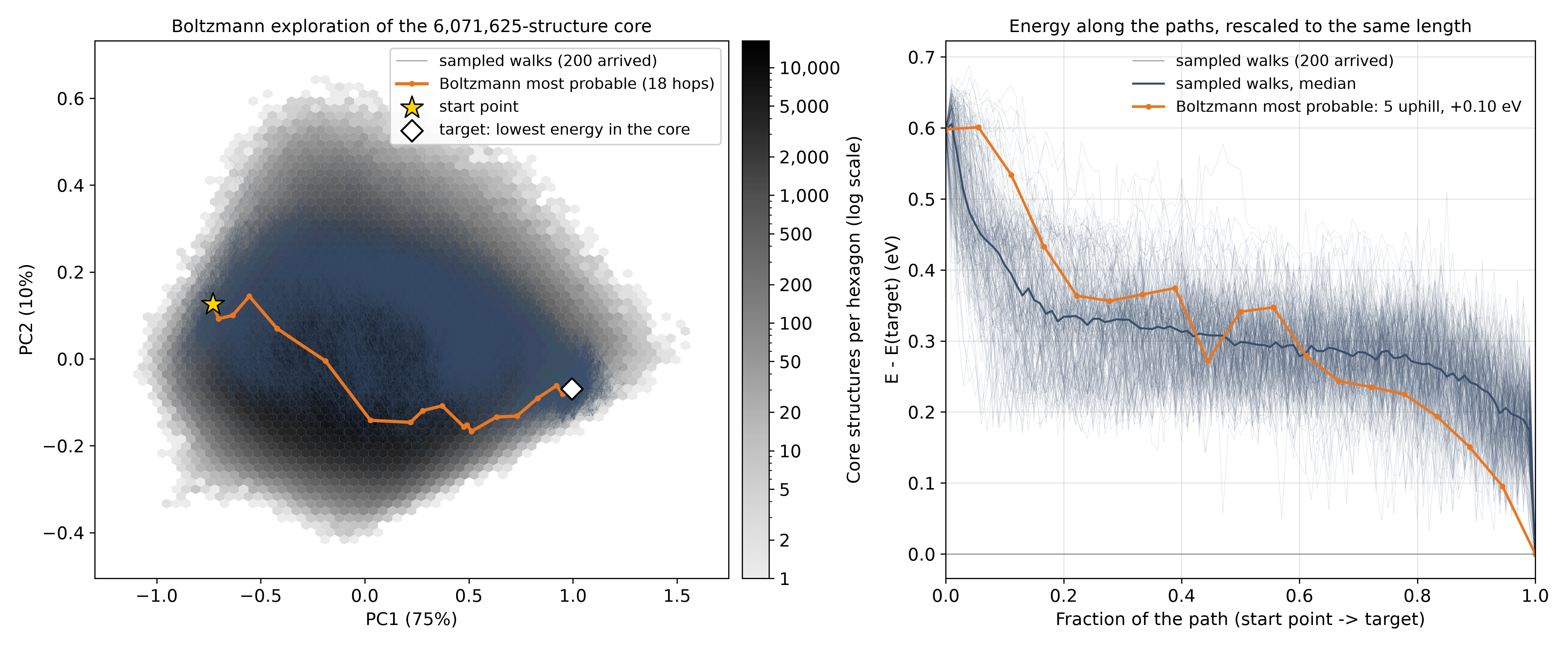}
    \caption{(left) The PCA representation of the 64-dimensional ADV global descriptors of the methane structures, with the paths taken through this space. Thin blue lines indicate the 200 sampled, loop-erased (no redundant journeys)Boltzmann-weighted random walks, and the orange line indicates the single most probable path. (right) The energy along the same paths relative to the lowest-energy structure, with each path rescaled to the same length. The median energy of all the sampled walks is also shown.}
    \label{fig:methane_path}
\end{figure}

Finally, each descriptor is represented by \(N\) hashes. The number of hashes each structure shares is a proxy for similarity. Therefore, one can lift out graphs of connected structures using a minimum threshold of shared hashes to rapidly discover entire networks. If one has energy values for structures, as we do in this dataset, we can further prune networks to an arbitrary level of energetic jumps. Finally, using a path-finding algorithm such as Dijkstra or a Boltzmann walk, we can connect any point within the graph to any other point. In figure~\ref{fig:methane_path}, we show demonstrative paths found using such a process from an arbitrary higher-energy point to the lowest-energy structure. We describe how the graph is built and explored in section~S10.

We sample 200 Boltzmann-weighted random walks on the hash graph. From each structure, a walker moves to a neighbor with probability proportional to
\begin{gather}
  P=\exp\left(-\frac{\max(0, \Delta E) + \alpha(1 - s/N)}{k_BT}\right),
\end{gather}
where \(s\) is the number of hashes the two structures share, so that uphill moves and moves between dissimilar structures are penalized. Each walker continues until it reaches the lowest-energy structure. We erase the loops from each walk and show the resulting routes together with their median energy profile. The `Boltzmann most probable' path is the single route with the highest probability under this transition rule, found with Dijkstra's algorithm on \(-\log P\). We show the structures along this path in figure~S10. These walks are a demonstrative exploration of the graph rather than a kinetic model: edges connect structurally similar structures rather than known transitions, and the transition rule does not satisfy detailed balance.

With a well-sampled potential energy surface, we could envision using this method to rapidly extract energy barrier estimates and recover approximate kinetic data from large datasets, such as nested sampling runs, previously constrained to only giving thermodynamic data. We will investigate this in future work.

\section{Conclusions}\label{sec:conclusions}
We have presented a new algorithm, MH, for removing duplicates and assessing the uniqueness of an incoming vector against the entire dataset. We show, in two new general benchmarks, that MH is comparable to the performance of the current standard deduplication method for small deviations and that performing uniqueness checks with it scales independently of dataset size. Memory becomes the next bottleneck at very large dataset sizes but can be severely reduced using a hybrid storage/RAM approach. This allows for the assessment of arbitrarily large datasets provided there is enough storage available on a single machine.

We demonstrate the utility of the MH algorithm on two large datasets and find that in the first it matches well with what is observed by DM in a realistic scenario and in the second it is able to identify areas in the dataset that are missing by performing 20 million uniqueness checks in under two hours (including assigning the global descriptor), far beyond what is practical to do with DM methods alone. We identify areas that are unexplored in the configuration space and should be considered key targets for enhancing such a dataset.

Finally, we demonstrate that the MH algorithm can be used to rapidly construct a graph of connected structures and find paths through this graph. This allows for the estimation of kinetic pathways through a well-sampled potential energy surface.
We provide the code for the MH and our fast DM implementation in the open-source Python package: \textsc{deduplicate\_lib} 
\section*{Acknowledgments}
We would like to acknowledge Damian Balaz, Dr. Patricia Poths, and Dr. Tom Demeyere for the discussions around this work. We thank the BMFTR for project funding associated with AdamBatt2 (03XP0558D) and SHIELD (03XPB124D). We also thank MPCDF for their maintenance of the computational resources used in this research.

Anthropic's Claude was used in this project to assist in the generation of plots and in development of the MH-hybrid method.

\section*{Data Availability}
All codes to generate the data used in this study are available publicly at \url{https://github.com/julianholland/soft_hashing_benchmarking}, which uses the open-source Python package: \textsc{deduplicate\_lib}.
\bibliography{references}

\providecommand{\latin}[1]{#1}
\makeatletter
\providecommand{\doi}
  {\begingroup\let\do\@makeother\dospecials
  \catcode`\{=1 \catcode`\}=2 \doi@aux}
\providecommand{\doi@aux}[1]{\endgroup\texttt{#1}}
\makeatother
\providecommand*\mcitethebibliography{\thebibliography}
\csname @ifundefined\endcsname{endmcitethebibliography}
  {\let\endmcitethebibliography\endthebibliography}{}
\begin{mcitethebibliography}{45}
\providecommand*\natexlab[1]{#1}
\providecommand*\mciteSetBstSublistMode[1]{}
\providecommand*\mciteSetBstMaxWidthForm[2]{}
\providecommand*\mciteBstWouldAddEndPuncttrue
  {\def\EndOfBibitem{\unskip.}}
\providecommand*\mciteBstWouldAddEndPunctfalse
  {\let\EndOfBibitem\relax}
\providecommand*\mciteSetBstMidEndSepPunct[3]{}
\providecommand*\mciteSetBstSublistLabelBeginEnd[3]{}
\providecommand*\EndOfBibitem{}
\mciteSetBstSublistMode{f}
\mciteSetBstMaxWidthForm{subitem}{(\alph{mcitesubitemcount})}
\mciteSetBstSublistLabelBeginEnd
  {\mcitemaxwidthsubitemform\space}
  {\relax}
  {\relax}

\bibitem[Fletcher \latin{et~al.}(2025)Fletcher, Bartók, and
  Pártay]{fletcher_optimal_2025}
Fletcher,~V.~G.; Bartók,~A.~P.; Pártay,~L.~B. Optimal Autonomous {MLIP}
  Dataset Building. arXiv:2508.08864, 2025\relax
\mciteBstWouldAddEndPuncttrue
\mciteSetBstMidEndSepPunct{\mcitedefaultmidpunct}
{\mcitedefaultendpunct}{\mcitedefaultseppunct}\relax
\EndOfBibitem
\bibitem[Riccius \latin{et~al.}(2026)Riccius, Reuter, Heenen, and
  Rogal]{riccius_finite-temperature_2026}
Riccius,~F.; Reuter,~K.; Heenen,~H.~H.; Rogal,~J. Finite-{Temperature}
  {Thermodynamics} of {Cu}(100) {Oxidation}: {Missing}-{Row} {Reconstruction},
  {Defect} {States}, and {Order}-{Disorder} {Transition} from {Nested}
  {Sampling}. arXiv:2608.12787, 2026\relax
\mciteBstWouldAddEndPuncttrue
\mciteSetBstMidEndSepPunct{\mcitedefaultmidpunct}
{\mcitedefaultendpunct}{\mcitedefaultseppunct}\relax
\EndOfBibitem
\bibitem[Holland \latin{et~al.}(2023)Holland, Demeyere, Bhandari, Hanke,
  Milman, and Skylaris]{holland_workflow_2023}
Holland,~J.; Demeyere,~T.; Bhandari,~A.; Hanke,~F.; Milman,~V.; Skylaris,~C.-K.
  A Workflow for Identifying Viable Crystal Structures with Partially Occupied
  Sites Applied to the Solid Electrolyte Cubic Li $_{\textrm{7}}$ La
  $_{\textrm{3}}$ Zr $_{\textrm{2}}$ O $_{\textrm{12}}$. \emph{J. Phys. Chem.
  Lett.} \textbf{2023}, \emph{14}, 10257--10262\relax
\mciteBstWouldAddEndPuncttrue
\mciteSetBstMidEndSepPunct{\mcitedefaultmidpunct}
{\mcitedefaultendpunct}{\mcitedefaultseppunct}\relax
\EndOfBibitem
\bibitem[Liu \latin{et~al.}(2025)Liu, Morrow, Ertural, Fragapane, Gardner,
  Naik, Zhou, George, and Deringer]{liu_automated_2025}
Liu,~Y.; Morrow,~J.~D.; Ertural,~C.; Fragapane,~N.~L.; Gardner,~J. L.~A.;
  Naik,~A.~A.; Zhou,~Y.; George,~J.; Deringer,~V.~L. An automated framework for
  exploring and learning potential-energy surfaces. \emph{Nat. Commun.}
  \textbf{2025}, \emph{16}, 7666\relax
\mciteBstWouldAddEndPuncttrue
\mciteSetBstMidEndSepPunct{\mcitedefaultmidpunct}
{\mcitedefaultendpunct}{\mcitedefaultseppunct}\relax
\EndOfBibitem
\bibitem[Holland \latin{et~al.}(2024)Holland, Makos, Zhang, Kollias, Lee,
  Rousseau, Glezakou, and Skylaris]{holland_asynchronous_2024}
Holland,~J.; Makos,~M.; Zhang,~D.; Kollias,~L.; Lee,~M.-s.; Rousseau,~R.;
  Glezakou,~V.; Skylaris,~C.-K. Asynchronous Swarm-Based Global Optimisation:
  Overcoming Premature Convergence to Produce Realistic Pt Nanoparticle
  Ensembles. ChemRxiv, 2024; DOI: 10.26434/chemrxiv-2024-hcj35\relax
\mciteBstWouldAddEndPuncttrue
\mciteSetBstMidEndSepPunct{\mcitedefaultmidpunct}
{\mcitedefaultendpunct}{\mcitedefaultseppunct}\relax
\EndOfBibitem
\bibitem[Donaldson \latin{et~al.}(2024)Donaldson, Lawrence, and
  Probert]{donaldson_genetic_2024}
Donaldson,~S.; Lawrence,~R.~A.; Probert,~M. I.~J. A Genetic Algorithm For
  Convex Hull Optimisation. arXiv:2404.14354, 2024\relax
\mciteBstWouldAddEndPuncttrue
\mciteSetBstMidEndSepPunct{\mcitedefaultmidpunct}
{\mcitedefaultendpunct}{\mcitedefaultseppunct}\relax
\EndOfBibitem
\bibitem[Christiansen \latin{et~al.}(2022)Christiansen, Rønne, and
  Hammer]{christiansen_atomistic_2022}
Christiansen,~M.-P.~V.; Rønne,~N.; Hammer,~B. Atomistic global optimization X:
  A Python package for optimization of atomistic structures. \emph{J. Chem.
  Phys.} \textbf{2022}, \emph{157}, 054701\relax
\mciteBstWouldAddEndPuncttrue
\mciteSetBstMidEndSepPunct{\mcitedefaultmidpunct}
{\mcitedefaultendpunct}{\mcitedefaultseppunct}\relax
\EndOfBibitem
\bibitem[Lv \latin{et~al.}(2012)Lv, Wang, Zhu, and Ma]{lv_particle-swarm_2012}
Lv,~J.; Wang,~Y.; Zhu,~L.; Ma,~Y. Particle-swarm structure prediction on
  clusters. \emph{J. Chem. Phys.} \textbf{2012}, \emph{137}, 084104\relax
\mciteBstWouldAddEndPuncttrue
\mciteSetBstMidEndSepPunct{\mcitedefaultmidpunct}
{\mcitedefaultendpunct}{\mcitedefaultseppunct}\relax
\EndOfBibitem
\bibitem[Karabin and Perez(2020)Karabin, and
  Perez]{karabin_entropy-maximization_2020}
Karabin,~M.; Perez,~D. An entropy-maximization approach to automated training
  set generation for interatomic potentials. \emph{J. Chem. Phys.}
  \textbf{2020}, \emph{153}, 094110\relax
\mciteBstWouldAddEndPuncttrue
\mciteSetBstMidEndSepPunct{\mcitedefaultmidpunct}
{\mcitedefaultendpunct}{\mcitedefaultseppunct}\relax
\EndOfBibitem
\bibitem[Stocker \latin{et~al.}(2020)Stocker, Csányi, Reuter, and
  Margraf]{stocker_machine_2020}
Stocker,~S.; Csányi,~G.; Reuter,~K.; Margraf,~J.~T. Machine learning in
  chemical reaction space. \emph{Nat. Commun.} \textbf{2020}, \emph{11},
  5505\relax
\mciteBstWouldAddEndPuncttrue
\mciteSetBstMidEndSepPunct{\mcitedefaultmidpunct}
{\mcitedefaultendpunct}{\mcitedefaultseppunct}\relax
\EndOfBibitem
\bibitem[Timmermann \latin{et~al.}(2021)Timmermann, Lee, Staacke, Margraf,
  Scheurer, and Reuter]{timmermann_data-efficient_2021}
Timmermann,~J.; Lee,~Y.; Staacke,~C.~G.; Margraf,~J.~T.; Scheurer,~C.;
  Reuter,~K. Data-efficient iterative training of Gaussian approximation
  potentials: Application to surface structure determination of rutile {IrO}2
  and {RuO}2. \emph{J. Chem. Phys.} \textbf{2021}, \emph{155}, 244107\relax
\mciteBstWouldAddEndPuncttrue
\mciteSetBstMidEndSepPunct{\mcitedefaultmidpunct}
{\mcitedefaultendpunct}{\mcitedefaultseppunct}\relax
\EndOfBibitem
\bibitem[Hinuma(2024)]{hinuma_hashing_2024}
Hinuma,~Y. Hashing to detect identical ordering of species in a shared
  sublattice. \emph{Sci. Technol. Adv. Mater.: Methods} \textbf{2024},
  \emph{4}, 2409626\relax
\mciteBstWouldAddEndPuncttrue
\mciteSetBstMidEndSepPunct{\mcitedefaultmidpunct}
{\mcitedefaultendpunct}{\mcitedefaultseppunct}\relax
\EndOfBibitem
\bibitem[Valle and Oganov(2010)Valle, and Oganov]{valle_crystal_2010}
Valle,~M.; Oganov,~A.~R. Crystal fingerprint space – a novel paradigm for
  studying crystal-structure sets. \emph{Acta Crystallogr., Sect. A: Found.
  Crystallogr.} \textbf{2010}, \emph{66}, 507--517\relax
\mciteBstWouldAddEndPuncttrue
\mciteSetBstMidEndSepPunct{\mcitedefaultmidpunct}
{\mcitedefaultendpunct}{\mcitedefaultseppunct}\relax
\EndOfBibitem
\bibitem[Yang and Ceder(2013)Yang, and Ceder]{yang_data-mined_2013}
Yang,~L.; Ceder,~G. Data-mined similarity function between material
  compositions. \emph{Phys. Rev. B} \textbf{2013}, \emph{88}, 224107\relax
\mciteBstWouldAddEndPuncttrue
\mciteSetBstMidEndSepPunct{\mcitedefaultmidpunct}
{\mcitedefaultendpunct}{\mcitedefaultseppunct}\relax
\EndOfBibitem
\bibitem[Xiao \latin{et~al.}(2023)Xiao, Li, Shi, Chen, Zhu, Chen, and
  Wang]{xiao_invertible_2023}
Xiao,~H.; Li,~R.; Shi,~X.; Chen,~Y.; Zhu,~L.; Chen,~X.; Wang,~L. An invertible,
  invariant crystal representation for inverse design of solid-state materials
  using generative deep learning. \emph{Nat. Commun.} \textbf{2023}, \emph{14},
  7027\relax
\mciteBstWouldAddEndPuncttrue
\mciteSetBstMidEndSepPunct{\mcitedefaultmidpunct}
{\mcitedefaultendpunct}{\mcitedefaultseppunct}\relax
\EndOfBibitem
\bibitem[Xu \latin{et~al.}(2025)Xu, Zhu, and Viswanathan]{xu_cloud_2025}
Xu,~C.; Zhu,~S.; Viswanathan,~V. {CLOUD}: A Scalable and Physics-Informed
  Foundation Model for Crystal Representation Learning. arXiv:2506.17345,
  2025\relax
\mciteBstWouldAddEndPuncttrue
\mciteSetBstMidEndSepPunct{\mcitedefaultmidpunct}
{\mcitedefaultendpunct}{\mcitedefaultseppunct}\relax
\EndOfBibitem
\bibitem[Lombardi \latin{et~al.}(2026)Lombardi, Riccius, Pare, Heenen, Reuter,
  and Scheurer]{lombardi_ezga_2026}
Lombardi,~J.~M.; Riccius,~F.; Pare,~C.~W.; Heenen,~H.~H.; Reuter,~K.;
  Scheurer,~C. {EZGA}: {An} evolutionary structure exploration framework.
  \emph{Comput. Phys. Commun.} \textbf{2026}, \emph{328}, 110354\relax
\mciteBstWouldAddEndPuncttrue
\mciteSetBstMidEndSepPunct{\mcitedefaultmidpunct}
{\mcitedefaultendpunct}{\mcitedefaultseppunct}\relax
\EndOfBibitem
\bibitem[Lombardi \latin{et~al.}(2027)Lombardi, Ducci, Panosetti, Heenen,
  Holland, Jakob, Riccius, Reuter, and Scheurer]{lombardi_ezga_2027}
Lombardi,~J.~M.; Ducci,~G.; Panosetti,~C.; Heenen,~H.~H.; Holland,~J.;
  Jakob,~K.; Riccius,~F.; Reuter,~K.; Scheurer,~C. {EZGA} transition kernels
  bridge structure discovery and thermodynamic sampling in one engine.
  \emph{SoftwareX} \textbf{2027}, \emph{37}, 103286\relax
\mciteBstWouldAddEndPuncttrue
\mciteSetBstMidEndSepPunct{\mcitedefaultmidpunct}
{\mcitedefaultendpunct}{\mcitedefaultseppunct}\relax
\EndOfBibitem
\bibitem[Bauer \latin{et~al.}(2022)Bauer, Probert, and
  Panosetti]{bauer_systematic_2022}
Bauer,~M.~N.; Probert,~M. I.~J.; Panosetti,~C. Systematic {Comparison} of
  {Genetic} {Algorithm} and {Basin} {Hopping} {Approaches} to the {Global}
  {Optimization} of {Si}(111) {Surface} {Reconstructions}. \emph{J. Phys. Chem.
  A} \textbf{2022}, \emph{126}, 3043--3056\relax
\mciteBstWouldAddEndPuncttrue
\mciteSetBstMidEndSepPunct{\mcitedefaultmidpunct}
{\mcitedefaultendpunct}{\mcitedefaultseppunct}\relax
\EndOfBibitem
\bibitem[Kulichenko \latin{et~al.}(2023)Kulichenko, Barros, Lubbers, Li,
  Messerly, Tretiak, Smith, and Nebgen]{kulichenko_uncertainty-driven_2023}
Kulichenko,~M.; Barros,~K.; Lubbers,~N.; Li,~Y.~W.; Messerly,~R.; Tretiak,~S.;
  Smith,~J.~S.; Nebgen,~B. Uncertainty-driven dynamics for active learning of
  interatomic potentials. \emph{Nat. Comput. Sci.} \textbf{2023}, \emph{3},
  230--239\relax
\mciteBstWouldAddEndPuncttrue
\mciteSetBstMidEndSepPunct{\mcitedefaultmidpunct}
{\mcitedefaultendpunct}{\mcitedefaultseppunct}\relax
\EndOfBibitem
\bibitem[Lonie and Zurek(2012)Lonie, and Zurek]{lonie_identifying_2012}
Lonie,~D.~C.; Zurek,~E. Identifying duplicate crystal structures: {XtalComp},
  an open-source solution. \emph{Comput. Phys. Commun.} \textbf{2012},
  \emph{183}, 690--697\relax
\mciteBstWouldAddEndPuncttrue
\mciteSetBstMidEndSepPunct{\mcitedefaultmidpunct}
{\mcitedefaultendpunct}{\mcitedefaultseppunct}\relax
\EndOfBibitem
\bibitem[De \latin{et~al.}(2016)De, Bartók, Csányi, and
  Ceriotti]{de_comparing_2016}
De,~S.; Bartók,~A.~P.; Csányi,~G.; Ceriotti,~M. Comparing molecules and
  solids across structural and alchemical space. \emph{Phys. Chem. Chem. Phys.}
  \textbf{2016}, \emph{18}, 13754--13769\relax
\mciteBstWouldAddEndPuncttrue
\mciteSetBstMidEndSepPunct{\mcitedefaultmidpunct}
{\mcitedefaultendpunct}{\mcitedefaultseppunct}\relax
\EndOfBibitem
\bibitem[Mavračić \latin{et~al.}(2018)Mavračić, Mocanu, Deringer, Csányi,
  and Elliott]{mavracic_similarity_2018}
Mavračić,~J.; Mocanu,~F.~C.; Deringer,~V.~L.; Csányi,~G.; Elliott,~S.~R.
  Similarity Between Amorphous and Crystalline Phases: The Case of
  {TiO}$_{\textrm{2}}$. \emph{J. Phys. Chem. Lett.} \textbf{2018}, \emph{9},
  2985--2990\relax
\mciteBstWouldAddEndPuncttrue
\mciteSetBstMidEndSepPunct{\mcitedefaultmidpunct}
{\mcitedefaultendpunct}{\mcitedefaultseppunct}\relax
\EndOfBibitem
\bibitem[Cheng \latin{et~al.}(2020)Cheng, Griffiths, Wengert, Kunkel, Stenczel,
  Zhu, Deringer, Bernstein, Margraf, Reuter, and Csanyi]{cheng_mapping_2020}
Cheng,~B.; Griffiths,~R.-R.; Wengert,~S.; Kunkel,~C.; Stenczel,~T.; Zhu,~B.;
  Deringer,~V.~L.; Bernstein,~N.; Margraf,~J.~T.; Reuter,~K.; Csanyi,~G.
  Mapping Materials and Molecules. \emph{Acc. Chem. Res.} \textbf{2020},
  \emph{53}, 1981--1991\relax
\mciteBstWouldAddEndPuncttrue
\mciteSetBstMidEndSepPunct{\mcitedefaultmidpunct}
{\mcitedefaultendpunct}{\mcitedefaultseppunct}\relax
\EndOfBibitem
\bibitem[Widdowson \latin{et~al.}(2022)Widdowson, Mosca, Pulido, Cooper, and
  Kurlin]{widdowson_average_2022}
Widdowson,~D.; Mosca,~M.~M.; Pulido,~A.; Cooper,~A.~I.; Kurlin,~V. Average
  minimum distances of periodic point sets – foundational invariants for
  mapping periodic crystals. \emph{{MATCH} Commun. Math. Comput. Chem.}
  \textbf{2022}, \emph{87}, 529--559\relax
\mciteBstWouldAddEndPuncttrue
\mciteSetBstMidEndSepPunct{\mcitedefaultmidpunct}
{\mcitedefaultendpunct}{\mcitedefaultseppunct}\relax
\EndOfBibitem
\bibitem[Zhu \latin{et~al.}(2016)Zhu, Amsler, Fuhrer, Schaefer, Faraji,
  Rostami, Ghasemi, Sadeghi, Grauzinyte, Wolverton, and
  Goedecker]{zhu_fingerprint_2016}
Zhu,~L.; Amsler,~M.; Fuhrer,~T.; Schaefer,~B.; Faraji,~S.; Rostami,~S.;
  Ghasemi,~S.~A.; Sadeghi,~A.; Grauzinyte,~M.; Wolverton,~C.; Goedecker,~S. A
  fingerprint based metric for measuring similarities of crystalline
  structures. \emph{J. Chem. Phys.} \textbf{2016}, \emph{144}, 034203\relax
\mciteBstWouldAddEndPuncttrue
\mciteSetBstMidEndSepPunct{\mcitedefaultmidpunct}
{\mcitedefaultendpunct}{\mcitedefaultseppunct}\relax
\EndOfBibitem
\bibitem[Siron \latin{et~al.}(2025)Siron, Djafar, Ramlaoui, Fayette, Rossello,
  Fako, {McDermott}, Therrien, Barroso-Luque, Cipcigan, Schwaller, Wolf, and
  Duval]{siron_lemat-bulk_2025}
Siron,~M.; Djafar,~I.; Ramlaoui,~A.; Fayette,~E.~d.; Rossello,~A.; Fako,~E.;
  {McDermott},~M.; Therrien,~F.; Barroso-Luque,~L.; Cipcigan,~F.;
  Schwaller,~P.; Wolf,~T.; Duval,~A. {LeMat}-Bulk: aggregating, and
  de-duplicating quantum chemistry materials databases. arXiv:2511.05178,
  2025\relax
\mciteBstWouldAddEndPuncttrue
\mciteSetBstMidEndSepPunct{\mcitedefaultmidpunct}
{\mcitedefaultendpunct}{\mcitedefaultseppunct}\relax
\EndOfBibitem
\bibitem[Fang \latin{et~al.}(2002)Fang, Wang, and Liu]{fang_movable_2002}
Fang,~Q.; Wang,~R.; Liu,~C. Movable hash algorithm for search of the neighbor
  atoms in molecular dynamics simulation. \emph{Comput. Mater. Sci.}
  \textbf{2002}, \emph{24}, 453--456\relax
\mciteBstWouldAddEndPuncttrue
\mciteSetBstMidEndSepPunct{\mcitedefaultmidpunct}
{\mcitedefaultendpunct}{\mcitedefaultseppunct}\relax
\EndOfBibitem
\bibitem[Meyer \latin{et~al.}(2025)Meyer, Duigou, Gricourt, and
  Faulon]{meyer_reverse_2025}
Meyer,~P.; Duigou,~T.; Gricourt,~G.; Faulon,~J.-L. Reverse engineering
  molecules from fingerprints through deterministic enumeration and generative
  models. \emph{J. Cheminf.} \textbf{2025}, \emph{17}, 157\relax
\mciteBstWouldAddEndPuncttrue
\mciteSetBstMidEndSepPunct{\mcitedefaultmidpunct}
{\mcitedefaultendpunct}{\mcitedefaultseppunct}\relax
\EndOfBibitem
\bibitem[S.~Nair \latin{et~al.}(2025)S.~Nair, Foppa, and
  Scheffler]{s_nair_interpretable_2025}
S.~Nair,~A.; Foppa,~L.; Scheffler,~M. Interpretable Bayesian Optimization for
  Catalyst Discovery. ChemRxiv, 2025; DOI: 10.26434/chemrxiv-2025-p5cxv\relax
\mciteBstWouldAddEndPuncttrue
\mciteSetBstMidEndSepPunct{\mcitedefaultmidpunct}
{\mcitedefaultendpunct}{\mcitedefaultseppunct}\relax
\EndOfBibitem
\bibitem[Bartók \latin{et~al.}(2013)Bartók, Kondor, and
  Csányi]{bartok_representing_2013}
Bartók,~A.~P.; Kondor,~R.; Csányi,~G. On representing chemical environments.
  \emph{Phys. Rev. B} \textbf{2013}, \emph{87}, 184115\relax
\mciteBstWouldAddEndPuncttrue
\mciteSetBstMidEndSepPunct{\mcitedefaultmidpunct}
{\mcitedefaultendpunct}{\mcitedefaultseppunct}\relax
\EndOfBibitem
\bibitem[Wang \latin{et~al.}(2009)Wang, Xiao, Suzek, Zhang, Wang, and
  Bryant]{wang_pubchem_2009}
Wang,~Y.; Xiao,~J.; Suzek,~T.~O.; Zhang,~J.; Wang,~J.; Bryant,~S.~H. {PubChem}:
  a public information system for analyzing bioactivities of small molecules.
  \emph{Nucleic Acids Res.} \textbf{2009}, \emph{37}, W623--W633\relax
\mciteBstWouldAddEndPuncttrue
\mciteSetBstMidEndSepPunct{\mcitedefaultmidpunct}
{\mcitedefaultendpunct}{\mcitedefaultseppunct}\relax
\EndOfBibitem
\bibitem[Ruddigkeit \latin{et~al.}(2012)Ruddigkeit, Van~Deursen, Blum, and
  Reymond]{ruddigkeit_enumeration_2012}
Ruddigkeit,~L.; Van~Deursen,~R.; Blum,~L.~C.; Reymond,~J.-L. Enumeration of 166
  Billion Organic Small Molecules in the Chemical Universe Database {GDB}-17.
  \emph{J. Chem. Inf. Model.} \textbf{2012}, \emph{52}, 2864--2875\relax
\mciteBstWouldAddEndPuncttrue
\mciteSetBstMidEndSepPunct{\mcitedefaultmidpunct}
{\mcitedefaultendpunct}{\mcitedefaultseppunct}\relax
\EndOfBibitem
\bibitem[Probst and Reymond(2018)Probst, and
  Reymond]{probst_probabilistic_2018}
Probst,~D.; Reymond,~J.-L. A probabilistic molecular fingerprint for big data
  settings. \emph{J. Cheminf.} \textbf{2018}, \emph{10}, 66\relax
\mciteBstWouldAddEndPuncttrue
\mciteSetBstMidEndSepPunct{\mcitedefaultmidpunct}
{\mcitedefaultendpunct}{\mcitedefaultseppunct}\relax
\EndOfBibitem
\bibitem[Charikar(2002)]{charikar_similarity_2002}
Charikar,~M.~S. Similarity estimation techniques from rounding algorithms.
  Proceedings of the thirty-fourth annual {ACM} symposium on Theory of
  computing. Montreal Quebec Canada, 2002; pp 380--388\relax
\mciteBstWouldAddEndPuncttrue
\mciteSetBstMidEndSepPunct{\mcitedefaultmidpunct}
{\mcitedefaultendpunct}{\mcitedefaultseppunct}\relax
\EndOfBibitem
\bibitem[Broder \latin{et~al.}(1998)Broder, Charikar, Frieze, and
  Mitzenmacher]{broder_min-wise_1998}
Broder,~A.~Z.; Charikar,~M.; Frieze,~A.~M.; Mitzenmacher,~M. Min-wise
  independent permutations (extended abstract). Proceedings of the thirtieth
  annual {ACM} symposium on {Theory} of computing - {STOC} '98. Dallas, Texas,
  United States, 1998; pp 327--336\relax
\mciteBstWouldAddEndPuncttrue
\mciteSetBstMidEndSepPunct{\mcitedefaultmidpunct}
{\mcitedefaultendpunct}{\mcitedefaultseppunct}\relax
\EndOfBibitem
\bibitem[Therrien \latin{et~al.}(2020)Therrien, Graf, and
  Stevanović]{therrien_matching_2020}
Therrien,~F.; Graf,~P.; Stevanović,~V. Matching crystal structures
  atom-to-atom. \emph{J. Chem. Phys.} \textbf{2020}, \emph{152}, 074106\relax
\mciteBstWouldAddEndPuncttrue
\mciteSetBstMidEndSepPunct{\mcitedefaultmidpunct}
{\mcitedefaultendpunct}{\mcitedefaultseppunct}\relax
\EndOfBibitem
\bibitem[Mighell(2002)]{mighell_lattice_2002}
Mighell,~A. Lattice matching ({LM}) - Prevention of inadvertent duplicate
  publications of crystal structures. \emph{J. Res. Natl. Inst. Stand.
  Technol.} \textbf{2002}, \emph{107}, 425\relax
\mciteBstWouldAddEndPuncttrue
\mciteSetBstMidEndSepPunct{\mcitedefaultmidpunct}
{\mcitedefaultendpunct}{\mcitedefaultseppunct}\relax
\EndOfBibitem
\bibitem[Ongari \latin{et~al.}(2022)Ongari, Talirz, Jablonka, Siderius, and
  Smit]{ongari_data-driven_2022}
Ongari,~D.; Talirz,~L.; Jablonka,~K.~M.; Siderius,~D.~W.; Smit,~B. Data-Driven
  Matching of Experimental Crystal Structures and Gas Adsorption Isotherms of
  Metal–Organic Frameworks. \emph{J. Chem. Eng. Data} \textbf{2022},
  \emph{67}, 1743--1756\relax
\mciteBstWouldAddEndPuncttrue
\mciteSetBstMidEndSepPunct{\mcitedefaultmidpunct}
{\mcitedefaultendpunct}{\mcitedefaultseppunct}\relax
\EndOfBibitem
\bibitem[Gordon(1990)]{gordon_constructing_1990}
Gordon,~A.~D. Constructing dissimilarity measures. \emph{J. Classif.}
  \textbf{1990}, \emph{7}, 257--269\relax
\mciteBstWouldAddEndPuncttrue
\mciteSetBstMidEndSepPunct{\mcitedefaultmidpunct}
{\mcitedefaultendpunct}{\mcitedefaultseppunct}\relax
\EndOfBibitem
\bibitem[Martirossyan \latin{et~al.}(2025)Martirossyan, Egg, Hoellmer, Karypis,
  Transtrum, Roitberg, Liu, Hennig, Tadmor, and
  Martiniani]{martirossyan_all_2025}
Martirossyan,~M.~M.; Egg,~T.; Hoellmer,~P.; Karypis,~G.; Transtrum,~M.;
  Roitberg,~A.; Liu,~M.; Hennig,~R.~G.; Tadmor,~E.~B.; Martiniani,~S. All that
  structure matches does not glitter. arXiv:2509.12178, 2025\relax
\mciteBstWouldAddEndPuncttrue
\mciteSetBstMidEndSepPunct{\mcitedefaultmidpunct}
{\mcitedefaultendpunct}{\mcitedefaultseppunct}\relax
\EndOfBibitem
\bibitem[Pickard(2020)]{pickard_airss_2020}
Pickard,~C.~J. {AIRSS} data for carbon at 10GPa and the C+N+H+O system at 1GPa.
  Materials Cloud, 2020; DOI: 10.24435/MATERIALSCLOUD:2020.0026/V1\relax
\mciteBstWouldAddEndPuncttrue
\mciteSetBstMidEndSepPunct{\mcitedefaultmidpunct}
{\mcitedefaultendpunct}{\mcitedefaultseppunct}\relax
\EndOfBibitem
\bibitem[Ong \latin{et~al.}(2013)Ong, Richards, Jain, Hautier, Kocher, Cholia,
  Gunter, Chevrier, Persson, and Ceder]{ong_python_2013}
Ong,~S.~P.; Richards,~W.~D.; Jain,~A.; Hautier,~G.; Kocher,~M.; Cholia,~S.;
  Gunter,~D.; Chevrier,~V.~L.; Persson,~K.~A.; Ceder,~G. Python Materials
  Genomics (pymatgen): A robust, open-source python library for materials
  analysis. \emph{Comput. Mater. Sci.} \textbf{2013}, \emph{68}, 314--319\relax
\mciteBstWouldAddEndPuncttrue
\mciteSetBstMidEndSepPunct{\mcitedefaultmidpunct}
{\mcitedefaultendpunct}{\mcitedefaultseppunct}\relax
\EndOfBibitem
\bibitem[Pozdnyakov \latin{et~al.}(2020)Pozdnyakov, Willatt, and
  Ceriotti]{pozdnyakov_randomly-displaced_2020}
Pozdnyakov,~S.; Willatt,~M.; Ceriotti,~M. Randomly-displaced methane
  configurations. Materials Cloud, 2020; DOI:
  10.24435/MATERIALSCLOUD:QY-DP\relax
\mciteBstWouldAddEndPuncttrue
\mciteSetBstMidEndSepPunct{\mcitedefaultmidpunct}
{\mcitedefaultendpunct}{\mcitedefaultseppunct}\relax
\EndOfBibitem
\end{mcitethebibliography}


\providecommand{\latin}[1]{#1}
\makeatletter
\providecommand{\doi}
  {\begingroup\let\do\@makeother\dospecials
  \catcode`\{=1 \catcode`\}=2 \doi@aux}
\providecommand{\doi@aux}[1]{\endgroup\texttt{#1}}
\makeatother
\providecommand*\mcitethebibliography{\thebibliography}
\csname @ifundefined\endcsname{endmcitethebibliography}
  {\let\endmcitethebibliography\endthebibliography}{}
\begin{mcitethebibliography}{27}
\providecommand*\natexlab[1]{#1}
\providecommand*\mciteSetBstSublistMode[1]{}
\providecommand*\mciteSetBstMaxWidthForm[2]{}
\providecommand*\mciteBstWouldAddEndPuncttrue
  {\def\EndOfBibitem{\unskip.}}
\providecommand*\mciteBstWouldAddEndPunctfalse
  {\let\EndOfBibitem\relax}
\providecommand*\mciteSetBstMidEndSepPunct[3]{}
\providecommand*\mciteSetBstSublistLabelBeginEnd[3]{}
\providecommand*\EndOfBibitem{}
\mciteSetBstSublistMode{f}
\mciteSetBstMaxWidthForm{subitem}{(\alph{mcitesubitemcount})}
\mciteSetBstSublistLabelBeginEnd
  {\mcitemaxwidthsubitemform\space}
  {\relax}
  {\relax}

\bibitem[Christiansen \latin{et~al.}(2022)Christiansen, Rønne, and
  Hammer]{christiansen_atomistic_2022}
Christiansen,~M.-P.~V.; Rønne,~N.; Hammer,~B. \emph{J. Chem. Phys.}
  \textbf{2022}, \emph{157}, 054701\relax
\mciteBstWouldAddEndPuncttrue
\mciteSetBstMidEndSepPunct{\mcitedefaultmidpunct}
{\mcitedefaultendpunct}{\mcitedefaultseppunct}\relax
\EndOfBibitem
\bibitem[Lv \latin{et~al.}(2012)Lv, Wang, Zhu, and Ma]{lv_particle-swarm_2012}
Lv,~J.; Wang,~Y.; Zhu,~L.; Ma,~Y. \emph{J. Chem. Phys.} \textbf{2012},
  \emph{137}, 084104\relax
\mciteBstWouldAddEndPuncttrue
\mciteSetBstMidEndSepPunct{\mcitedefaultmidpunct}
{\mcitedefaultendpunct}{\mcitedefaultseppunct}\relax
\EndOfBibitem
\bibitem[Holland \latin{et~al.}(2024)Holland, Makos, Zhang, Kollias, Lee,
  Rousseau, Glezakou, and Skylaris]{holland_asynchronous_2024}
Holland,~J.; Makos,~M.; Zhang,~D.; Kollias,~L.; Lee,~M.-s.; Rousseau,~R.;
  Glezakou,~V.; Skylaris,~C.-K. Asynchronous Swarm-Based Global Optimisation:
  Overcoming Premature Convergence to Produce Realistic Pt Nanoparticle
  Ensembles. ChemRxiv, 2024; DOI: 10.26434/chemrxiv-2024-hcj35\relax
\mciteBstWouldAddEndPuncttrue
\mciteSetBstMidEndSepPunct{\mcitedefaultmidpunct}
{\mcitedefaultendpunct}{\mcitedefaultseppunct}\relax
\EndOfBibitem
\bibitem[Donaldson \latin{et~al.}(2024)Donaldson, Lawrence, and
  Probert]{donaldson_genetic_2024}
Donaldson,~S.; Lawrence,~R.~A.; Probert,~M. I.~J. A Genetic Algorithm For
  Convex Hull Optimisation. arXiv:2404.14354, 2024\relax
\mciteBstWouldAddEndPuncttrue
\mciteSetBstMidEndSepPunct{\mcitedefaultmidpunct}
{\mcitedefaultendpunct}{\mcitedefaultseppunct}\relax
\EndOfBibitem
\bibitem[De \latin{et~al.}(2016)De, Bartók, Csányi, and
  Ceriotti]{de_comparing_2016}
De,~S.; Bartók,~A.~P.; Csányi,~G.; Ceriotti,~M. \emph{Phys. Chem. Chem.
  Phys.} \textbf{2016}, \emph{18}, 13754--13769\relax
\mciteBstWouldAddEndPuncttrue
\mciteSetBstMidEndSepPunct{\mcitedefaultmidpunct}
{\mcitedefaultendpunct}{\mcitedefaultseppunct}\relax
\EndOfBibitem
\bibitem[Mavračić \latin{et~al.}(2018)Mavračić, Mocanu, Deringer, Csányi,
  and Elliott]{mavracic_similarity_2018}
Mavračić,~J.; Mocanu,~F.~C.; Deringer,~V.~L.; Csányi,~G.; Elliott,~S.~R.
  \emph{J. Phys. Chem. Lett.} \textbf{2018}, \emph{9}, 2985--2990\relax
\mciteBstWouldAddEndPuncttrue
\mciteSetBstMidEndSepPunct{\mcitedefaultmidpunct}
{\mcitedefaultendpunct}{\mcitedefaultseppunct}\relax
\EndOfBibitem
\bibitem[Cheng \latin{et~al.}(2020)Cheng, Griffiths, Wengert, Kunkel, Stenczel,
  Zhu, Deringer, Bernstein, Margraf, Reuter, and Csanyi]{cheng_mapping_2020}
Cheng,~B.; Griffiths,~R.-R.; Wengert,~S.; Kunkel,~C.; Stenczel,~T.; Zhu,~B.;
  Deringer,~V.~L.; Bernstein,~N.; Margraf,~J.~T.; Reuter,~K.; Csanyi,~G.
  \emph{Acc. Chem. Res.} \textbf{2020}, \emph{53}, 1981--1991\relax
\mciteBstWouldAddEndPuncttrue
\mciteSetBstMidEndSepPunct{\mcitedefaultmidpunct}
{\mcitedefaultendpunct}{\mcitedefaultseppunct}\relax
\EndOfBibitem
\bibitem[Zhu \latin{et~al.}(2016)Zhu, Amsler, Fuhrer, Schaefer, Faraji,
  Rostami, Ghasemi, Sadeghi, Grauzinyte, Wolverton, and
  Goedecker]{zhu_fingerprint_2016}
Zhu,~L.; Amsler,~M.; Fuhrer,~T.; Schaefer,~B.; Faraji,~S.; Rostami,~S.;
  Ghasemi,~S.~A.; Sadeghi,~A.; Grauzinyte,~M.; Wolverton,~C.; Goedecker,~S.
  \emph{J. Chem. Phys.} \textbf{2016}, \emph{144}, 034203\relax
\mciteBstWouldAddEndPuncttrue
\mciteSetBstMidEndSepPunct{\mcitedefaultmidpunct}
{\mcitedefaultendpunct}{\mcitedefaultseppunct}\relax
\EndOfBibitem
\bibitem[Therrien \latin{et~al.}(2020)Therrien, Graf, and
  Stevanović]{therrien_matching_2020}
Therrien,~F.; Graf,~P.; Stevanović,~V. \emph{J. Chem. Phys.} \textbf{2020},
  \emph{152}, 074106\relax
\mciteBstWouldAddEndPuncttrue
\mciteSetBstMidEndSepPunct{\mcitedefaultmidpunct}
{\mcitedefaultendpunct}{\mcitedefaultseppunct}\relax
\EndOfBibitem
\bibitem[Karabin and Perez(2020)Karabin, and
  Perez]{karabin_entropy-maximization_2020}
Karabin,~M.; Perez,~D. \emph{J. Chem. Phys.} \textbf{2020}, \emph{153},
  094110\relax
\mciteBstWouldAddEndPuncttrue
\mciteSetBstMidEndSepPunct{\mcitedefaultmidpunct}
{\mcitedefaultendpunct}{\mcitedefaultseppunct}\relax
\EndOfBibitem
\bibitem[Stocker \latin{et~al.}(2020)Stocker, Csányi, Reuter, and
  Margraf]{stocker_machine_2020}
Stocker,~S.; Csányi,~G.; Reuter,~K.; Margraf,~J.~T. \emph{Nat. Commun.}
  \textbf{2020}, \emph{11}, 5505\relax
\mciteBstWouldAddEndPuncttrue
\mciteSetBstMidEndSepPunct{\mcitedefaultmidpunct}
{\mcitedefaultendpunct}{\mcitedefaultseppunct}\relax
\EndOfBibitem
\bibitem[Timmermann \latin{et~al.}(2021)Timmermann, Lee, Staacke, Margraf,
  Scheurer, and Reuter]{timmermann_data-efficient_2021}
Timmermann,~J.; Lee,~Y.; Staacke,~C.~G.; Margraf,~J.~T.; Scheurer,~C.;
  Reuter,~K. \emph{J. Chem. Phys.} \textbf{2021}, \emph{155}, 244107\relax
\mciteBstWouldAddEndPuncttrue
\mciteSetBstMidEndSepPunct{\mcitedefaultmidpunct}
{\mcitedefaultendpunct}{\mcitedefaultseppunct}\relax
\EndOfBibitem
\bibitem[Holland \latin{et~al.}(2023)Holland, Demeyere, Bhandari, Hanke,
  Milman, and Skylaris]{holland_workflow_2023}
Holland,~J.; Demeyere,~T.; Bhandari,~A.; Hanke,~F.; Milman,~V.; Skylaris,~C.-K.
  \emph{J. Phys. Chem. Lett.} \textbf{2023}, \emph{14}, 10257--10262\relax
\mciteBstWouldAddEndPuncttrue
\mciteSetBstMidEndSepPunct{\mcitedefaultmidpunct}
{\mcitedefaultendpunct}{\mcitedefaultseppunct}\relax
\EndOfBibitem
\bibitem[Hinuma(2024)]{hinuma_hashing_2024}
Hinuma,~Y. \emph{Sci. Technol. Adv. Mater.: Methods} \textbf{2024}, \emph{4},
  2409626\relax
\mciteBstWouldAddEndPuncttrue
\mciteSetBstMidEndSepPunct{\mcitedefaultmidpunct}
{\mcitedefaultendpunct}{\mcitedefaultseppunct}\relax
\EndOfBibitem
\bibitem[Ong \latin{et~al.}(2013)Ong, Richards, Jain, Hautier, Kocher, Cholia,
  Gunter, Chevrier, Persson, and Ceder]{ong_python_2013}
Ong,~S.~P.; Richards,~W.~D.; Jain,~A.; Hautier,~G.; Kocher,~M.; Cholia,~S.;
  Gunter,~D.; Chevrier,~V.~L.; Persson,~K.~A.; Ceder,~G. \emph{Comput. Mater.
  Sci.} \textbf{2013}, \emph{68}, 314--319\relax
\mciteBstWouldAddEndPuncttrue
\mciteSetBstMidEndSepPunct{\mcitedefaultmidpunct}
{\mcitedefaultendpunct}{\mcitedefaultseppunct}\relax
\EndOfBibitem
\bibitem[Lonie and Zurek(2012)Lonie, and Zurek]{lonie_identifying_2012}
Lonie,~D.~C.; Zurek,~E. \emph{Comput. Phys. Commun.} \textbf{2012}, \emph{183},
  690--697\relax
\mciteBstWouldAddEndPuncttrue
\mciteSetBstMidEndSepPunct{\mcitedefaultmidpunct}
{\mcitedefaultendpunct}{\mcitedefaultseppunct}\relax
\EndOfBibitem
\bibitem[Mighell(2002)]{mighell_lattice_2002}
Mighell,~A. \emph{J. Res. Natl. Inst. Stand. Technol.} \textbf{2002},
  \emph{107}, 425\relax
\mciteBstWouldAddEndPuncttrue
\mciteSetBstMidEndSepPunct{\mcitedefaultmidpunct}
{\mcitedefaultendpunct}{\mcitedefaultseppunct}\relax
\EndOfBibitem
\bibitem[Widdowson \latin{et~al.}(2022)Widdowson, Mosca, Pulido, Cooper, and
  Kurlin]{widdowson_average_2022}
Widdowson,~D.; Mosca,~M.~M.; Pulido,~A.; Cooper,~A.~I.; Kurlin,~V.
  \emph{{MATCH} Commun. Math. Comput. Chem.} \textbf{2022}, \emph{87},
  529--559\relax
\mciteBstWouldAddEndPuncttrue
\mciteSetBstMidEndSepPunct{\mcitedefaultmidpunct}
{\mcitedefaultendpunct}{\mcitedefaultseppunct}\relax
\EndOfBibitem
\bibitem[Ongari \latin{et~al.}(2022)Ongari, Talirz, Jablonka, Siderius, and
  Smit]{ongari_data-driven_2022}
Ongari,~D.; Talirz,~L.; Jablonka,~K.~M.; Siderius,~D.~W.; Smit,~B. \emph{J.
  Chem. Eng. Data} \textbf{2022}, \emph{67}, 1743--1756\relax
\mciteBstWouldAddEndPuncttrue
\mciteSetBstMidEndSepPunct{\mcitedefaultmidpunct}
{\mcitedefaultendpunct}{\mcitedefaultseppunct}\relax
\EndOfBibitem
\bibitem[Siron \latin{et~al.}(2025)Siron, Djafar, Ramlaoui, Fayette, Rossello,
  Fako, {McDermott}, Therrien, Barroso-Luque, Cipcigan, Schwaller, Wolf, and
  Duval]{siron_lemat-bulk_2025}
Siron,~M.; Djafar,~I.; Ramlaoui,~A.; Fayette,~E.~d.; Rossello,~A.; Fako,~E.;
  {McDermott},~M.; Therrien,~F.; Barroso-Luque,~L.; Cipcigan,~F.;
  Schwaller,~P.; Wolf,~T.; Duval,~A. {LeMat}-Bulk: aggregating, and
  de-duplicating quantum chemistry materials databases. arXiv:2511.05178,
  2025\relax
\mciteBstWouldAddEndPuncttrue
\mciteSetBstMidEndSepPunct{\mcitedefaultmidpunct}
{\mcitedefaultendpunct}{\mcitedefaultseppunct}\relax
\EndOfBibitem
\bibitem[Probst and Reymond(2018)Probst, and
  Reymond]{probst_probabilistic_2018}
Probst,~D.; Reymond,~J.-L. \emph{J. Cheminf.} \textbf{2018}, \emph{10},
  66\relax
\mciteBstWouldAddEndPuncttrue
\mciteSetBstMidEndSepPunct{\mcitedefaultmidpunct}
{\mcitedefaultendpunct}{\mcitedefaultseppunct}\relax
\EndOfBibitem
\bibitem[Valle and Oganov(2010)Valle, and Oganov]{valle_crystal_2010}
Valle,~M.; Oganov,~A.~R. \emph{Acta Crystallogr., Sect. A: Found. Crystallogr.}
  \textbf{2010}, \emph{66}, 507--517\relax
\mciteBstWouldAddEndPuncttrue
\mciteSetBstMidEndSepPunct{\mcitedefaultmidpunct}
{\mcitedefaultendpunct}{\mcitedefaultseppunct}\relax
\EndOfBibitem
\bibitem[Laakso \latin{et~al.}(2023)Laakso, Himanen, Homm, Morooka, J{\"a}ger,
  Todorovi{\'c}, and Rinke]{dscribe2}
Laakso,~J.; Himanen,~L.; Homm,~H.; Morooka,~E.~V.; J{\"a}ger,~M.~O.;
  Todorovi{\'c},~M.; Rinke,~P. \emph{J. Chem. Phys.} \textbf{2023}, \emph{158},
  234802\relax
\mciteBstWouldAddEndPuncttrue
\mciteSetBstMidEndSepPunct{\mcitedefaultmidpunct}
{\mcitedefaultendpunct}{\mcitedefaultseppunct}\relax
\EndOfBibitem
\bibitem[Huo and Rupp(2022)Huo, and Rupp]{huo_unified_2022}
Huo,~H.; Rupp,~M. \emph{Mach. Learn.: Sci. Technol.} \textbf{2022}, \emph{3},
  045017\relax
\mciteBstWouldAddEndPuncttrue
\mciteSetBstMidEndSepPunct{\mcitedefaultmidpunct}
{\mcitedefaultendpunct}{\mcitedefaultseppunct}\relax
\EndOfBibitem
\bibitem[Bartók \latin{et~al.}(2013)Bartók, Kondor, and
  Csányi]{bartok_representing_2013}
Bartók,~A.~P.; Kondor,~R.; Csányi,~G. \emph{Phys. Rev. B} \textbf{2013},
  \emph{87}, 184115\relax
\mciteBstWouldAddEndPuncttrue
\mciteSetBstMidEndSepPunct{\mcitedefaultmidpunct}
{\mcitedefaultendpunct}{\mcitedefaultseppunct}\relax
\EndOfBibitem
\bibitem[Hjorth~Larsen \latin{et~al.}(2017)Hjorth~Larsen, Jørgen~Mortensen,
  Blomqvist, Castelli, Christensen, Dułak, Friis, Groves, Hammer, Hargus,
  Hermes, Jennings, Bjerre~Jensen, Kermode, Kitchin, Leonhard~Kolsbjerg, Kubal,
  Kaasbjerg, Lysgaard, Bergmann~Maronsson, Maxson, Olsen, Pastewka, Peterson,
  Rostgaard, Schiøtz, Schütt, Strange, Thygesen, Vegge, Vilhelmsen, Walter,
  Zeng, and Jacobsen]{hjorth_larsen_atomic_2017}
Hjorth~Larsen,~A. \latin{et~al.}  \emph{J. Phys.: Condens. Matter}
  \textbf{2017}, \emph{29}, 273002\relax
\mciteBstWouldAddEndPuncttrue
\mciteSetBstMidEndSepPunct{\mcitedefaultmidpunct}
{\mcitedefaultendpunct}{\mcitedefaultseppunct}\relax
\EndOfBibitem
\end{mcitethebibliography}
\end{document}


\maketitle
\beginsupplement

\section{Uses of Duplicate Detection Algorithms in Computational Materials Science}\label{sec:lit_ddas}

For each paper we record the global descriptor, the type of DDA, and what the DDA was used for (table~\ref{tab:lit_ddas}). We assign the DDA type as follows: \emph{distance matrix} when structures are compared through pairwise distances between their global descriptors and called duplicates below a tolerance; \emph{single hash} when one hash (or exact key) of the descriptor is looked up; and \emph{locality-sensitive hash} when several hashes of parts of the descriptor are compared. DDAs that do not fit these categories (atom-to-atom matching, box-based niching, exact lattice matching) are listed with their own description and are left out of the summary table in the main text.

\begin{table}[H]
\footnotesize
\caption{Examples of literature usage of duplicate detection algorithms (DDAs) along with the global descriptor and the primary algorithm they were used with.}\label{tab:lit_ddas}
\setlength{\extrarowheight}{4pt}
\begin{tabu} to \linewidth {X[1,c] X[1.5,c] X[1.1,c] X[0.9,c]}

\hline
Author(s) & Global Descriptor & Type of DDA & Use of DDA \\
\hline
\citeauthor{christiansen_atomistic_2022} (2022) \cite{christiansen_atomistic_2022} & Eigenvalues of nearest-neighbor Laplacian matrix & Single hash & Global optimization\\
\citeauthor{lv_particle-swarm_2012} (2012)\cite{lv_particle-swarm_2012} & Bond characterization matrix & Distance matrix & Global optimization\\
\citeauthor{holland_asynchronous_2024} (2024)\cite{holland_asynchronous_2024} & Atomic distance vector & Distance matrix & Global optimization\\
\citeauthor{donaldson_genetic_2024} (2024) \cite{donaldson_genetic_2024} & Pareto front position, convex hull position & Box-based niching & Global optimization\\
\citeauthor{de_comparing_2016} (2016)\cite{de_comparing_2016} & Best-match of local atomic environment descriptors, mean of local atomic environment descriptors, regularized entropy match of local atomic environment descriptors & Distance matrix & Characterization\\
\citeauthor{mavracic_similarity_2018} (2018)\cite{mavracic_similarity_2018} & Mean of local atomic environment descriptors & Distance matrix & Characterization\\
\citeauthor{cheng_mapping_2020} (2020)\cite{cheng_mapping_2020} & Mean of local atomic environment descriptors & Distance matrix & Characterization\\
\citeauthor{zhu_fingerprint_2016} (2016)\cite{zhu_fingerprint_2016} & Local atomic environment matrix & Atom to atom match & Characterization\\
\citeauthor{therrien_matching_2020} (2020)\cite{therrien_matching_2020} & Euclidean distance cost matrix between atomic positions & Atom to atom match & Characterization\\
\citeauthor{karabin_entropy-maximization_2020} (2020) \cite{karabin_entropy-maximization_2020} & Distribution of local atomic environment descriptors & Distance matrix & Active learning\\
\citeauthor{stocker_machine_2020} (2020)\cite{stocker_machine_2020} & Mean of local atomic environment descriptors & Distance matrix & Active learning\\
\citeauthor{timmermann_data-efficient_2021} (2021)\cite{timmermann_data-efficient_2021} & Minimal similarity of local atomic environment descriptors & Distance matrix & Active learning\\
\citeauthor{holland_workflow_2023} (2023)\cite{holland_workflow_2023} & Atomic distance vector tally & Distance matrix & Exhaustive search\\
\citeauthor{hinuma_hashing_2024} (2024)\cite{hinuma_hashing_2024} & Two averaged local descriptors & Single hash & Exhaustive search\\
\citeauthor{ong_python_2013} (2013)\cite{ong_python_2013} & \textsc{Pymatgen} object (or a user-defined collection of sub-objects) & Pre-grouping with single hash, on-the-fly distance calculation & General\\
\citeauthor{lonie_identifying_2012} (2012)\cite{lonie_identifying_2012} & Lattice characteristics and atomic positions & Distance matrix & General\\
\citeauthor{mighell_lattice_2002} (2002)\cite{mighell_lattice_2002} & Lattice characteristics & Exact match & Dataset cleaning\\
\citeauthor{widdowson_average_2022} (2022)\cite{widdowson_average_2022} & Average minimum distance & Distance matrix & Dataset cleaning\\
\citeauthor{ongari_data-driven_2022} (2022)\cite{ongari_data-driven_2022} & Pore volume + geometrical fingerprint & Single hash & Dataset cleaning\\
\citeauthor{siron_lemat-bulk_2025} (2025)\cite{siron_lemat-bulk_2025} & Graph-based fingerprint & Single hash & Dataset cleaning\\
\citeauthor{probst_probabilistic_2018} (2018)\cite{probst_probabilistic_2018} & Graph-based fingerprint & Locality-sensitive hash & Dataset cleaning\\
\citeauthor{valle_crystal_2010} (2010)\cite{valle_crystal_2010} & Atomic distance vector & Distance matrix & Structure discovery\\
\hline
\end{tabu}
\end{table}

\section{Global Descriptors}
\subsection{Atomic Distance Vector}\label{sec:adv_demo}

\begin{figure}[H]
    \centering
    \includegraphics[width=0.95\linewidth]{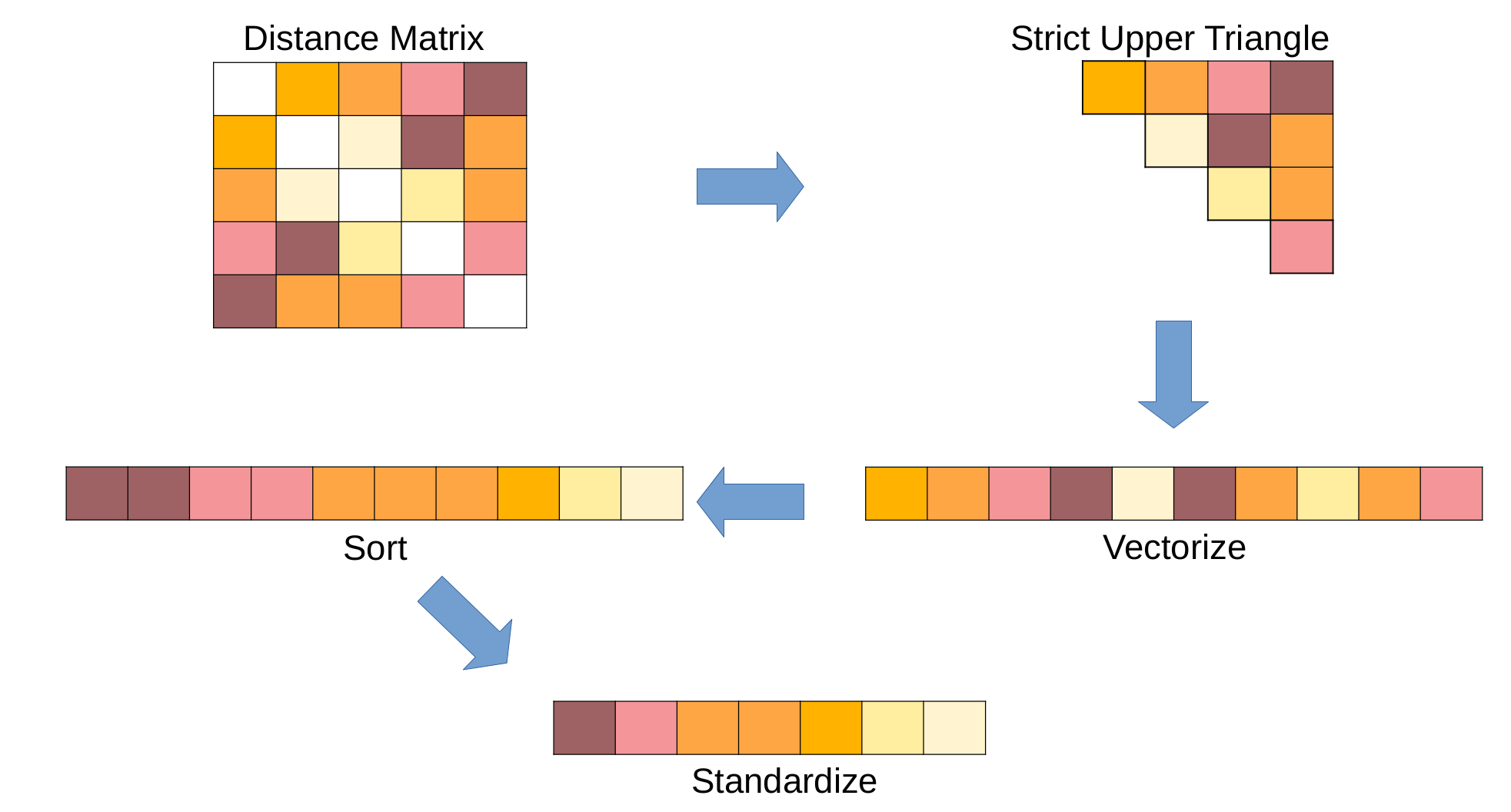}
    \caption{The construction of the atomic distance vector global descriptor. Each color shade represents a different atomic distance.}
    \label{fig:adv_schematic}
\end{figure}

The atomic distance vector (ADV) is our own simple global descriptor, which we have used previously.\cite{holland_workflow_2023} This descriptor is very similar to that of \citeauthor{valle_crystal_2010},\cite{valle_crystal_2010} where we compute, flatten, and sort the atomic distance array. We outline its full construction in 
algorithm~\ref{alg:adv_creation} and figure~\ref{fig:adv_schematic}. This global descriptor is very quick to calculate but contains no information about the cell, and is element-agnostic. This means that different structures can sometimes return the same global descriptor. We use it here because of its human interpretability and relative simplicity, which allow us to more easily observe the effects of the DDAs, the subject of this paper. We would recommend using a more advanced descriptor in most cases, but for the purposes of evaluating the speed of our DDAs it serves as a simple baseline from which we can improve.

\begin{algorithm}
\caption{Atomic distance vector global descriptor construction}\label{alg:adv_creation}

\begin{algorithmic}[1]
\State Calculate the atomic distance matrix \(M_{ij}\) (i.e., the distance between every pair of atoms within a given structure)
\State Take the strict upper triangle matrix: \(\text{triu}_{+}(M_{ij})\)
\State Vectorize the non-zero upper triangle elements: \(\vec{m_k}, k\neq 0\)
\State Sort \(\vec{m_k}\) by distance magnitude: \(d_{\text{ADV}}\)
\State Divide \(\vec{m_k}\) by a fixed maximum distance \(d_{\text{max}}\)
\If{the number of elements in \(\vec{m_k}\) is not the same as the desired length \(L\)}
    \State Normalize \(\vec{m_k}\) to a fixed length \(L\) by either downsampling or interpolating the vector to length \(L\)
\EndIf
\State Return \(\vec{m_k}\) as the ADV, \(d_{\text{ADV}}\)

\end{algorithmic}
\end{algorithm}

\subsubsection{Example Atomic Distance Vectors}
\begin{figure}[H]
    \centering
    \includegraphics[width=0.95\linewidth]{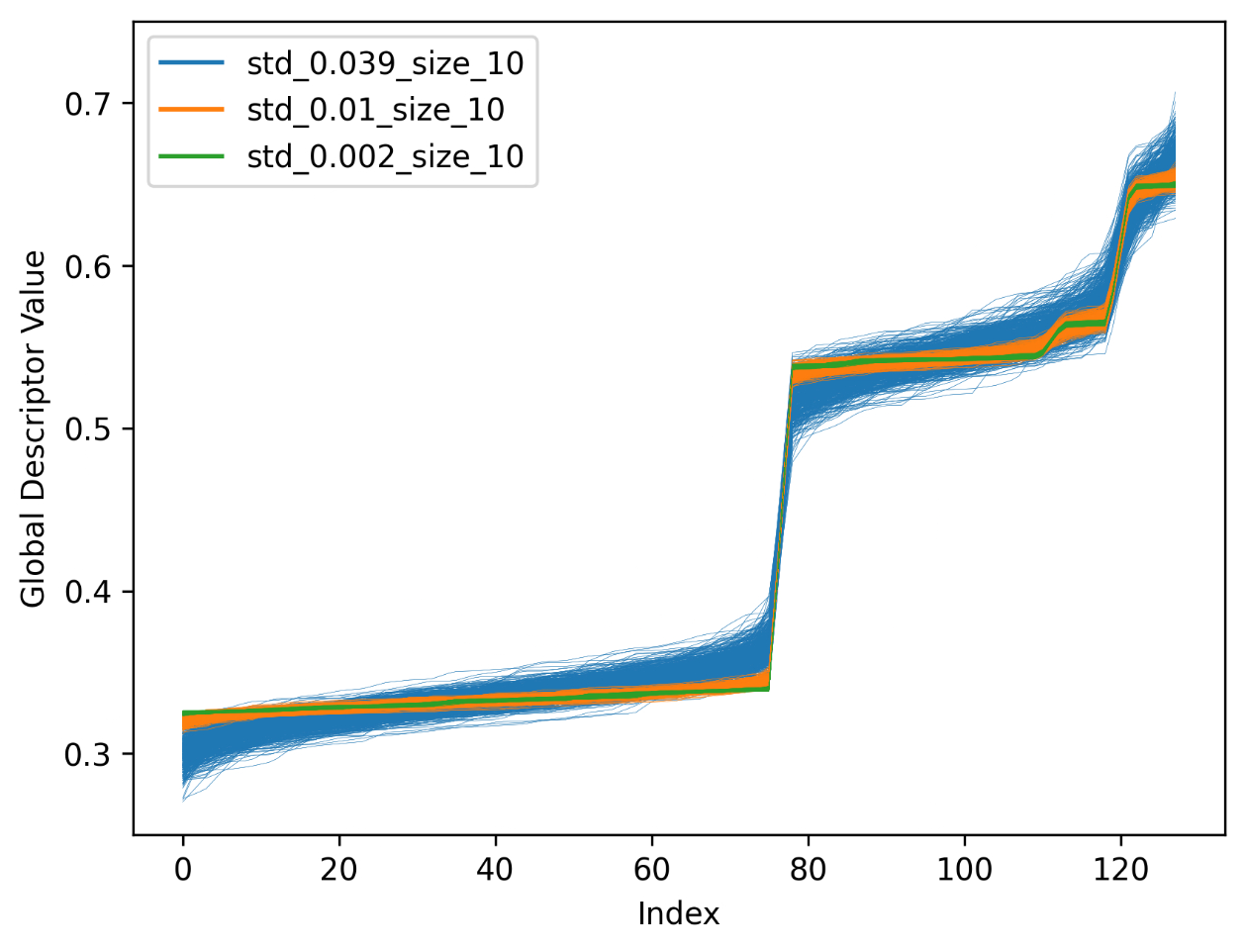}
    \caption{The atomic distance vector global descriptor for 1000 structures of a given target standard deviation (\(\sigma\)) of low-x isomers and equidistant-x isomers constructed from 10-atom Lennard-Jones global minimum structures.}
    \label{fig:adv_sigma}
\end{figure}

Figure~\ref{fig:adv_sigma} shows the ADVs of structures rattled with different standard deviations of the Cartesian coordinates. We see that a broader displacement distribution of the atoms results in a broader distribution of ADV lines. This separation enables us to distinguish the different structures for a given tolerance.

\subsection{Global Descriptor Settings}\label{sec:gd_settings}
Every global descriptor is a fixed-length vector. Table~\ref{tab:gd_settings} lists the length used in each part of this work.

\textbf{ADV.} The ADV (algorithm~\ref{alg:adv_creation}) divides all distances by a fixed maximum distance \(d_{\text{max}}\), so that its elements are of order one. We use \(d_{\text{max}} = 10\) (in the structures' length units) for the C-VII, timing, methane, and LJ38 studies, and the length of the simulation cell diagonal in the unique-duplicate transition point benchmark. Its natural length is \(n(n-1)/2\) for \(n\) atoms (703 for LJ38); where a fixed length is required, the sorted distance vector is downsampled or interpolated to that length.

\textbf{MBTR and \textsc{GlobalSOAP}.} Both are computed with the \textsf{DScribe} package\cite{dscribe2}.
The species and periodicity are taken from each structure. The MBTR\cite{huo_unified_2022} is the two-body (\(k=2\)) term with inverse interatomic distances as the geometry function, a grid from 0 to 1 with Gaussian broadening \(\sigma = 0.1\), exponential weighting with a scale of 0.5 and a cutoff of \(10^{-3}\), and \(\ell_2\) normalization. The \textsc{GlobalSOAP} is the SOAP\cite{bartok_representing_2013} power spectrum averaged over all atoms before summation over neighbors (\textsf{DScribe}'s ``inner'' average)\cite{de_comparing_2016}, with a cutoff radius of 6~\AA{} and Gaussian-type orbital radial basis functions. The resulting vector is divided by its largest element. For both descriptors, the resolution is chosen from the requested vector length in table~\ref{tab:gd_settings}. For MBTR we use the largest number of grid points, and for \textsc{GlobalSOAP} the combination of \(n_{\text{max}}\) and \(l_{\text{max}}\) that gives the longest output not exceeding that length. Any remaining entries are zero-padded.

\begin{table}[H]
\centering
\caption{Global descriptor lengths used in each study. ``Natural'' is the full sorted distance vector, \(n(n-1)/2\) for \(n\) atoms.}
\label{tab:gd_settings}
\begin{tabular}{lccc}
\hline
Study & ADV & MBTR & \textsc{GlobalSOAP} \\
\hline
Unique-duplicate transition point (LJ 2--10) & natural & 256 & 256 \\
LJ38 cluster recovery & natural (703) & 256 & 256 \\
Timings and large-scale timings & 128 & -- & -- \\
C-VII & 128 & 128 & 128 \\
Methane & 64 & -- & -- \\
\hline
\end{tabular}
\end{table}

\section{Duplicate Detection Algorithms Step by Step}\label{sec:ddas_sbs}
In algorithm~\ref{alg:dmb_dda} we show how we perform a uniqueness check for a trial structure \(x_j\).
\begin{algorithm}
\caption{Distance matrix duplicate detection algorithm}\label{alg:dmb_dda}
\begin{algorithmic}[1]
\State Assign a normalized, fixed-length global descriptor \(g_j\) to the candidate structure \(x_j\)
\For{each global descriptor \(g_i\) in the database of structures \(X\)}
    \State Calculate the Euclidean distance \(d_{ij}\) between \(g_j\) and \(g_i\) \State Add \(d_{ij}\) to the distance vector \(\vec{d}\)
\EndFor
\If{all values of \(\vec{d}\) are above the tolerance \(t\)}
    \State \(x_j\) is sufficiently unique
\Else
    \State \(x_j\) is similar enough to a structure in \(X\) to be considered a duplicate
\EndIf
\end{algorithmic}
\end{algorithm}

Step 2 in algorithm~\ref{alg:dmb_dda} is the computational bottleneck in DM DDAs, as the number of operations scales with database size.\footnote{We note that instead of Euclidean distances, one could use the mean absolute distance or the cosine distance to construct the matrix. Neither would improve speed drastically, but either could improve quality.}

The implementations we find in the literature typically use Python. To make the comparison of these conventional DDAs against other algorithms as fair as possible, we have enhanced them with low-level code blocks implemented using the just-in-time compiler Numba.

We are aware that there are other state-of-the-art methods that construct `internal' distance matrices where each value inside the global descriptor is represented by a vector. For example, a global descriptor has been constructed where each element is a local SOAP descriptor\cite{de_comparing_2016}. Such implementations improve the accuracy of structural representations but also increase the computational time and memory required, which we avoid in this work. 

In algorithm~\ref{alg:eh_dda} we show how we perform a uniqueness check for an incoming structure using MH. SH is the same algorithm with a single hash (\(N=1\)).
\begin{algorithm}
\caption{Multi hashing duplicate detection algorithm}\label{alg:eh_dda}
\begin{algorithmic}[1]
\State Draw \(N\) scale factors once, \(s_k=|z_k|\) with \(z_k\sim\mathcal{N}(0,1)\), \(k=1,\ldots,N\). The same scale factors are used for every structure
\State Assign a fixed-length global descriptor \(\vec{g}_j\) to the candidate structure \(x_j\)
\For{each scale factor \(s_k\)}
    \State Scale the descriptor by \(s_k\) and round every element to the nearest point of a grid with spacing \(t\) (the tolerance): \(\vec{r}_{jk}\)
    \State Hash \(\vec{r}_{jk}\): \(h_{jk}\)
    \State Look up \(h_{jk}\) in hash table \(k\) of the structure database \(X\)
\EndFor
\State Compute the fraction of the \(N\) look-ups that clash: \(c_j\)
\If{\(c_j\) is below the acceptance threshold \(a\)}
    \State \(x_j\) is sufficiently unique
\Else
    \State \(x_j\) is similar enough to a structure in the structure database \(X\) to be considered a duplicate
\EndIf
\end{algorithmic}
\end{algorithm}

The acceptance threshold is set in multiples \(n_\sigma\in\{1,2,3,4\}\) of a standard deviation, \(a=\operatorname{erf}(n_\sigma/\sqrt{2})\), i.e., 68.3\%, 95.4\%, 99.7\%, or 99.99\% of the hashes. We use \(n_\sigma=1\) throughout. When a whole dataset is deduplicated at once, a structure is kept as unique if it is the earliest member of its hash bucket in at least a fraction \(a\) of the \(N\) hash tables, so each group of near-duplicates keeps exactly one structure.
\section{Convergence of the Number of Hashes \(N\)}\label{sec:mh_convergence}

\begin{figure}
    \centering
    \includegraphics[width=0.95\linewidth]{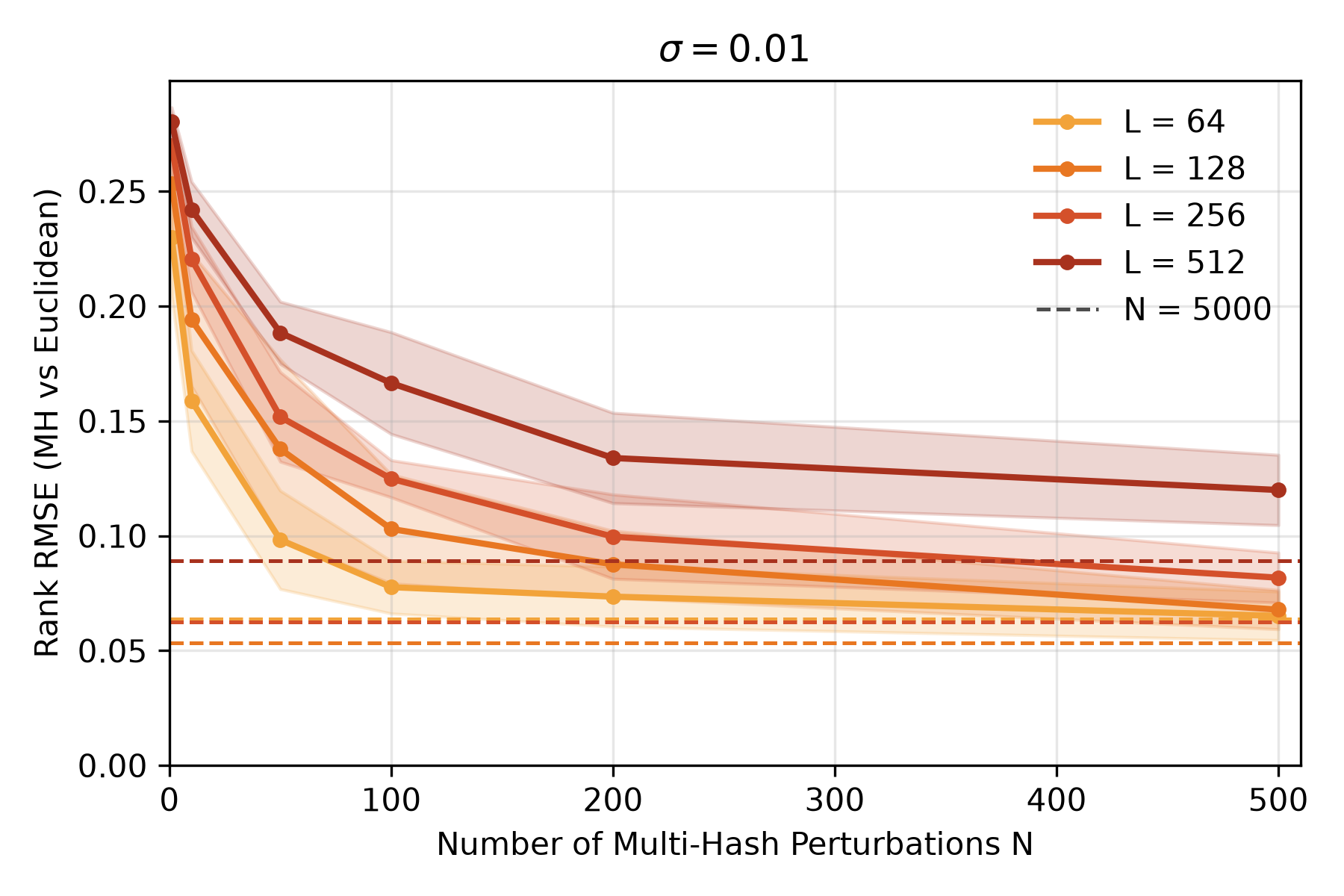}
    \caption{The rank RMSE between the Euclidean distance and the hash distance for 100 randomized vectors of lengths (L) 64, 128, 256, and 512 with a standard deviation of 0.01. The dashed lines represent the large-\(N\) limit for each vector length.}
    \label{fig:mh_convergence}
\end{figure}

Multi hashing approximates the distance between two global descriptors by creating \(N\) smeared versions of each descriptor and hashing them. The larger \(N\) is, the more accurate our distance approximation becomes. In figure~\ref{fig:mh_convergence} we show how the number of hash look-ups affects the accuracy of the distance approximation.

We converge \(N\) for 100 randomized vectors of lengths (\(L\)) 64, 128, 256, and 512 with a standard deviation of 0.01. We compute the Euclidean distances between the randomized vectors and the corresponding hash distances. We then compute the rank RMSE between the two distance metrics, shown in figure~\ref{fig:mh_convergence}.

We see that the rank RMSE converges to a minimum value between 0.05 and 0.1 at very large \(N\), indicating a floor on the absolute accuracy of the approximation. Larger vector lengths tend to have larger floors. Very low hash counts result in a large rank RMSE and experience a log-like decay. We find \(N=200\) to be sufficiently large such that the rank RMSE is no more than 5\% larger than the large-\(N\) limit for all vector lengths. We therefore use \(N=200\) throughout this work.

\begin{figure}
    \centering
    \includegraphics[width=0.95\linewidth]{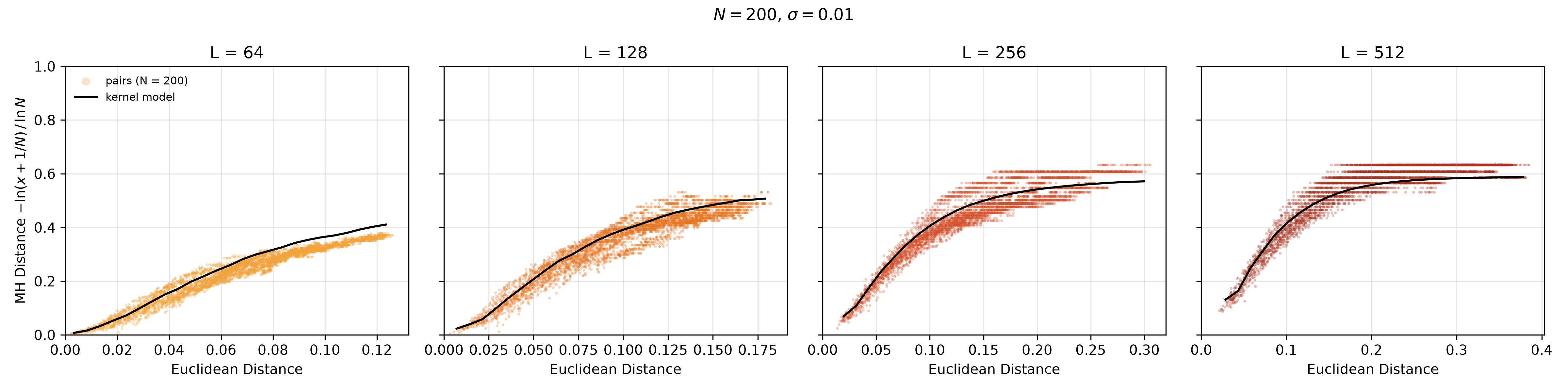}
    \caption{The relationship between the hash distance and the Euclidean distance for varying vector lengths (\(L\)).}
    \label{fig:mh_euclidean_rship}
\end{figure}

We find the relationship between hash clashes and the Euclidean distance can be described as
\begin{gather}\label{eq:euclid_rship}
    d_{\text{Euclidean}} = 1 + \frac{\ln(d_{\text{hash}} + 1/N)}{\ln N},
\end{gather}

where \(d_{\text{Euclidean}}\) is the Euclidean distance and \(d_{\text{hash}}\) is the hash distance defined as 1 minus the fraction of hash collisions. We plot this relationship for varying \(L\) in figure~\ref{fig:mh_euclidean_rship}. 

In this plot we observe three key regimes of the relationship between the hash distance and the Euclidean distance:
\begin{enumerate}
    \item A flat region at small Euclidean distances, where the hash distance is too coarse to resolve small differences in the Euclidean distance, i.e., the hash distance is 0 for all small Euclidean distances. This is what we typically consider the ``identical'' region.
    \item A linear region at intermediate distances, where the hash distance is approximately linear in the Euclidean distance. This is the region where the hash distance is a good approximation of the Euclidean distance. This is where equation~\ref{eq:euclid_rship} is valid.
    \item Another flat region at large Euclidean distances, where the hash distance is too coarse to resolve large differences in the Euclidean distance, i.e., the hash distance is 1 for all large Euclidean distances. This is what we typically consider the ``unrelated'' region.
\end{enumerate}

For good distance estimates we therefore want most pairs to lie in the linear region. We can tune the tolerance to ensure that we are in this region for a given dataset.

The model curve in figure~\ref{fig:mh_euclidean_rship} is the value that the predictions would converge to at \(N\to\infty\).
\section{Tuning the Tolerances}\label{sec:tolerance}
To ensure that the clustering comparisons in this work are fair we need a standardized way of finding tolerance values based on the data and the algorithm used. In the main text we describe two methods to do this: the natural tolerance plateau probe (NTPP) and perturbed dataset recovery (PDR). We show the precise steps of these methods in algorithms~\ref{alg:ntpp} and \ref{alg:pdr} respectively. Both rely on the binary search in algorithm~\ref{alg:binary_search}.

\subsection{Natural Tolerance Plateau Probe}\label{sec:ntpp}
We have developed a method for determining the tolerance called the natural tolerance plateau probe (NTPP). NTPP is performed for a given dataset by determining the loosest value at which all structures are considered unique and the tightest value at which all structures are considered duplicates. We then interpolate between those tolerance values for a given number of steps\footnote{We can normalize this process by making the number of steps equal to the number of structures in the dataset we are tuning.} and determine the number of predicted unique structures using our DDA. When the gradient of this probe over tolerance values is close to 0 we have reached a point at which changing the tolerance does not affect the number of structures predicted to be unique. The existence of a tolerance stability plateau implies the existence of structures in our dataset that are mutually unique/similar enough that small changes in tolerance do not affect their classification. An example of such a probe, for the C-VII dataset, is shown in figure~7 of the main text. 
This yields several candidate values, one at the center of each plateau. Depending on the use case, different values will be more appropriate. For structure matching we typically choose the plateau with the smallest tolerance value.

When every structure is equally different from (or similar to) every other, the number of unique structures falls linearly with the tolerance. For cases similar to this idealized scenario, i.e., with multiple small plateaus, it is difficult to determine a natural grouping, possibly because there is no natural way to group the descriptors. Also, before a DDA is needed, one might not have a large dataset of structures to use. In these cases one may need to turn to our second method of tolerance selection: perturbed dataset recovery (PDR). 
\begin{algorithm}
    \caption{Natural tolerance plateau probe (NTPP)}
    \label{alg:ntpp}
    \begin{algorithmic}[1]
        \Require A dataset of \(M\) structures with global descriptors, a DDA, and a number of probe steps \(K\)
        \State Find \(t_\text{low}\), the largest tolerance at which all \(M\) structures are unique (algorithm~\ref{alg:binary_search})
        \State Find \(t_\text{high}\), the smallest tolerance at which (almost) no structures are unique (algorithm~\ref{alg:binary_search}). In our applications this is the tolerance at which fewer than 5\% of the structures remain unique
        \For{\(K\) tolerance values \(t_k\) between \(t_\text{low}\) and \(t_\text{high}\)}
            \State Run the DDA on the dataset at \(t_k\) and record the number of unique structures \(n(t_k)\) and the number of structures newly eliminated since \(t_{k-1}\)
        \EndFor
        \State Find the plateaus: ranges of consecutive \(t_k\) over which \(n(t_k)\) is constant, i.e., the gradient of \(n\) with respect to \(t\) is close to 0 (equivalently, no new eliminations)
        \State Discard the trivial plateaus at either end (all unique, all duplicates)
        \State Return the center of the chosen plateau as the tolerance. For structure matching this is typically the plateau at the smallest tolerance
    \end{algorithmic}
\end{algorithm}

\subsection{Perturbed Dataset Recovery}\label{sec:pdr}
PDR was inspired by \citeauthor{lonie_identifying_2012}'s validation of the XtalComp duplicate-detection algorithm.\cite{lonie_identifying_2012} \citeauthor{lonie_identifying_2012} built test sets of known duplicates by displacing every atom of a reference crystal structure by a small, randomly oriented noise vector (of length 0.005~\AA{}), chosen to mimic the numerical noise left by a computational geometry optimization. Because these structures are, by construction, the same as their references, a suitable comparison tolerance must classify them as duplicates while still distinguishing genuinely different structures.

We adopt the same idea, using a positional rattle\cite{hjorth_larsen_atomic_2017} as the source of noise, and turn it into a procedure for choosing the tolerance itself. We generate a tuning dataset from a small number of known unique key structures whose atomic positions are perturbed with a given standard deviation \(\sigma\). Provided the perturbations are significantly smaller than the differences between the key structures, a range of tolerances (a plateau) exists in which the perturbed structures collapse back onto exactly the number of key structures. We find the edges of this plateau with the binary search in algorithm~\ref{alg:binary_search} and choose a tolerance from it. The steps are given in algorithm~\ref{alg:pdr}.
\begin{algorithm}
    \caption{Perturbed dataset recovery (PDR)}
    \label{alg:pdr}
    \begin{algorithmic}[1]
        \Require \(K\) key structures known to be unique, a rattle standard deviation \(\sigma\), a number of copies \(m\), and a DDA
        \For{each key structure}
            \State Create \(m\) copies with every atomic position displaced by Gaussian noise of standard deviation \(\sigma\) (ASE's rattle, a different seed per copy)
        \EndFor
        \State Compute the global descriptors of the key structures and all perturbed copies: the tuning dataset
        \State Find the smallest tolerance \(t_\text{tight}\) at which the tuning dataset contains exactly \(K\) unique structures (algorithm~\ref{alg:binary_search})
        \State Find the largest such tolerance \(t_\text{loose}\) (algorithm~\ref{alg:binary_search})
        \State Return \(t_\text{tight}\), \(t_\text{loose}\), or their average, depending on how strict the duplicate detection should be
    \end{algorithmic}
\end{algorithm}

In the unique-duplicate transition point benchmark (section~\ref{sec:2gi_si}) we use \(K=2\) and \(t_\text{tight}\).

\subsection{Binary Search}\label{sec:binary_search}
Both of these algorithms need to find a tolerance value that results in a specific number of unique structures. We can do this by performing a binary search over the tolerance values. The steps of this binary search are outlined in algorithm~\ref{alg:binary_search}.
\begin{algorithm}
\caption{Binary search tuning}\label{alg:binary_search}
\begin{algorithmic}[1]
\Require A dataset of \(N\) structures and a target of \(n\) unique structures
\State Set \(t_\text{max}\) and \(t_\text{min}\), set \(t=\frac{t_\text{max} + t_\text{min}}{2}\)
\For{a user-determined number of refinements (30 in this work)}
    \State Perform a structure clustering with the chosen DDA
    \If{the number of unique structures found is higher than \(n\)}
        \State Set \(t_\text{min}=t\)
    \Else
        \State Set \(t_\text{max}=t\)
    \EndIf
    \State Set \(t=\frac{t_\text{max} + t_\text{min}}{2}\)
\EndFor
\State Return \(t\)
\end{algorithmic}
\end{algorithm}

\subsection{Temperature of Tuning Datasets from the Energy Standard Deviation}\label{sec:temp_e_dataset}

If we want to relate \(\sigma\) to something more physical, we can compute the energy for each structure within the tuning dataset. In principle any energy evaluator is suitable; we use the Lennard-Jones energy throughout this paper. The standard deviation of the calculated energies per atom, \(\sigma_\varepsilon\), allows us to assign an expected temperature at which this ensemble could be produced. 

\begin{gather}\label{eq:std_dev_to_t}
    T=\frac{2}{3}\frac{\sigma_\varepsilon}{k_B}
\end{gather}

where \(k_B\) is the Boltzmann constant. This is helpful because it is often difficult to judge what a reasonable \(\sigma\) for the rattle function would be.

We would like to highlight that this is an optional step and that practically all steps of the algorithms presented in this work require no energy evaluations.

\section{Unique-Duplicate Transition Point}\label{sec:2gi_si}
In the main text we summarize the unique-duplicate transition point accuracy benchmark. Here we give its full construction, the score, and the results for each global descriptor and cluster size. The benchmark interpolates between two groups of structures, so we call its score \(Q_{\text{2GI}}\) (two-group interpolation).

\subsection{Construction}
We want a DDA to distinguish atomic structures in increasingly noisy conditions. Furthermore, we want the transition from a recognized (duplicate) structure to a unique structure to occur reliably at a user-determined level. The simplest scenario that tests both creates two distinct key structures, tunes a tolerance value with PDR (section~\ref{sec:pdr}) at a given noise level, and then determines where the transition from duplicate to unique occurs by checking structures interpolated between the two key structures (figure~2 of the main text). Structures close to either key structure should be duplicates of it; structures in between should be unique.

We start with three particles along a line. The two key structures are one with equidistant particles, the equidistant-x isomer (ExI), and one where the central particle sits at the equilibrium distance from one of the end particles, the low-x isomer (LxI). This three-particle case can be considered a Lennard-Jones (LJ) cluster of size 2, mirrored. Robustness is easier to attain with only three particles in a line. We increase the complexity by replacing the end particles with global minimum LJ clusters of sizes 3 to 10. This complicates the configuration space and often reduces the sensitivity of a global descriptor to the movement of a single atom, which makes the transition harder to find. It also gives a consistent and unbiased way to scale up the number of particles. The precise steps are given in algorithm~\ref{alg:2gi} for the three-particle case and in algorithm~\ref{alg:2gi_lj} for LJ clusters of any size.

\subsection{Score}
We wish to weight equally the correct detection of duplicates and the correct detection of unique structures. Let \(x_i\) be the position of the moving atom along the interpolation path for the interpolated structure \(i\), and \(\sigma_x\) the standard deviation of the moving atom's \(x\)-coordinate over the perturbed copies used for tuning. An interpolated structure is \emph{inside} the tolerance radius if \(x_i\) lies within \(\sigma_x\) of the moving atom's position in the LxI or in the ExI, and \emph{outside} otherwise. With \(D_i=1\) if the DDA reports structure \(i\) as a duplicate of the LxI or ExI and \(D_i=0\) otherwise,
\begin{gather}
    q_{\text{in}}=\frac{1}{|I_\text{in}|}\sum_{i\in I_\text{in}}D_i, \qquad
    q_{\text{out}}=\frac{1}{|I_\text{out}|}\sum_{i\in I_\text{out}}\left(1-D_i\right),
\end{gather}
where \(I_\text{in}\) and \(I_\text{out}\) are the interpolated structures inside and outside the tolerance radii. The score is
\begin{gather}\label{eq:q2gi}
    Q_{\text{2GI}}=q_{\text{in}}+q_{\text{out}}-1, \qquad 0\le q_{\text{in}}, q_{\text{out}} \le 1 .
\end{gather}
A score of 1 indicates `perfect' detection, where the transition from duplicate to unique occurs exactly at the edges of the tolerance radii. A score of 0 indicates that there is no correlation between the duplicate detection and the interpolated structure. Any negative score indicates a serious problem, as the DDA is assigning uniqueness when it should be assigning duplicates and vice versa.

To compare DDAs over a range of cluster sizes we average the scores of the LJ cluster sizes 2 to \(n\),
\begin{gather}\label{eq:mu_q2gi}
    \mu Q_{\text{2GI}}^{n}=\frac{1}{n-1}\sum^{n}_{m=2}Q_{\text{2GI}}(m),
\end{gather}
with \(n=10\) in this work. The hashing-based methods are run 5 times with different scale-factor seeds, and we report the mean (and standard deviation) over the seeds.

\begin{algorithm}[H]
\caption{Constructing the unique-duplicate transition point benchmark for three particles (LJ cluster size 2)}\label{alg:2gi}
\begin{algorithmic}[1]
\State Create a structure of two LJ atoms separated by the equilibrium bond distance \(d=2^{1/6}\approx1.122\) (LJ reduced units). The outer atom is the moving atom
\State Translate the structure so that its center of mass is at the origin and rotate it so that the moving atom lies on the x-axis
\State Place the structure in an orthogonal cell of side length \(L=20+d\)
\State Create perturbed copies of this structure by rattling the positions with a target standard deviation \(\sigma\), and rotate each so that the moving atom lies on the x-axis
\For{the unperturbed structure and each perturbed copy}
    \State Mirror the structure, without the moving atom, through the plane \(x=L/4\) and add the mirrored atoms to the structure to create the low-x isomer (LxI)
    \State Move the moving atom to \((L/4, 0, 0)\), equidistant from the two other atoms, to create the equidistant-x isomer (ExI)
\EndFor
\State Tune the tolerance on the perturbed LxIs and ExIs with PDR (algorithm~\ref{alg:pdr}): the smallest tolerance at which exactly two unique structures are found, all LxIs (\(A\)) and all ExIs (\(B\))
\State Compute \(\sigma_x\), the standard deviation of the moving atom's x-coordinate over the perturbed copies
\For{a user-determined number of interpolation steps (\(10^4\) in this work)}
    \State Create a variable-x isomer (VxI): the unperturbed LxI with the moving atom moved along the x-axis, from \(\sigma_x\) before its LxI position to \(\sigma_x\) beyond \(L/4\)
    \State Check the VxI for uniqueness against a dataset containing only the unperturbed LxI and ExI (the VxI is not added) and record whether it is a duplicate of either (\(D_i\))
\EndFor
\State Use equation~\ref{eq:q2gi} to assign the \(Q_{\text{2GI}}\) score
\end{algorithmic}
\end{algorithm}

\begin{algorithm}[H]
\caption{Constructing the unique-duplicate transition point benchmark for Lennard-Jones clusters}\label{alg:2gi_lj}
\begin{algorithmic}[1]
\State Select a global minimum LJ cluster with a user-determined number of atoms (3 to 10 in this work)
\State Choose the atom furthest from the center of mass as the moving atom
\State Translate the cluster so that its center of mass is at the origin and rotate it so that the moving atom lies on the x-axis
\State Place the cluster in an orthogonal cell of side length \(L=20+w\), where \(w\) is the largest x-distance from the moving atom to any atom of the cluster
\State Continue as in algorithm~\ref{alg:2gi} from the creation of the perturbed copies. The mirrored cluster (without the moving atom) forms the second group, and in the ExI the moving atom sits at \((L/4,0,0)\), equidistant from the two LJ clusters
\end{algorithmic}
\end{algorithm}

\subsection{Results}
\begin{figure}[H]
    \centering
    \includegraphics[width=0.75\linewidth]{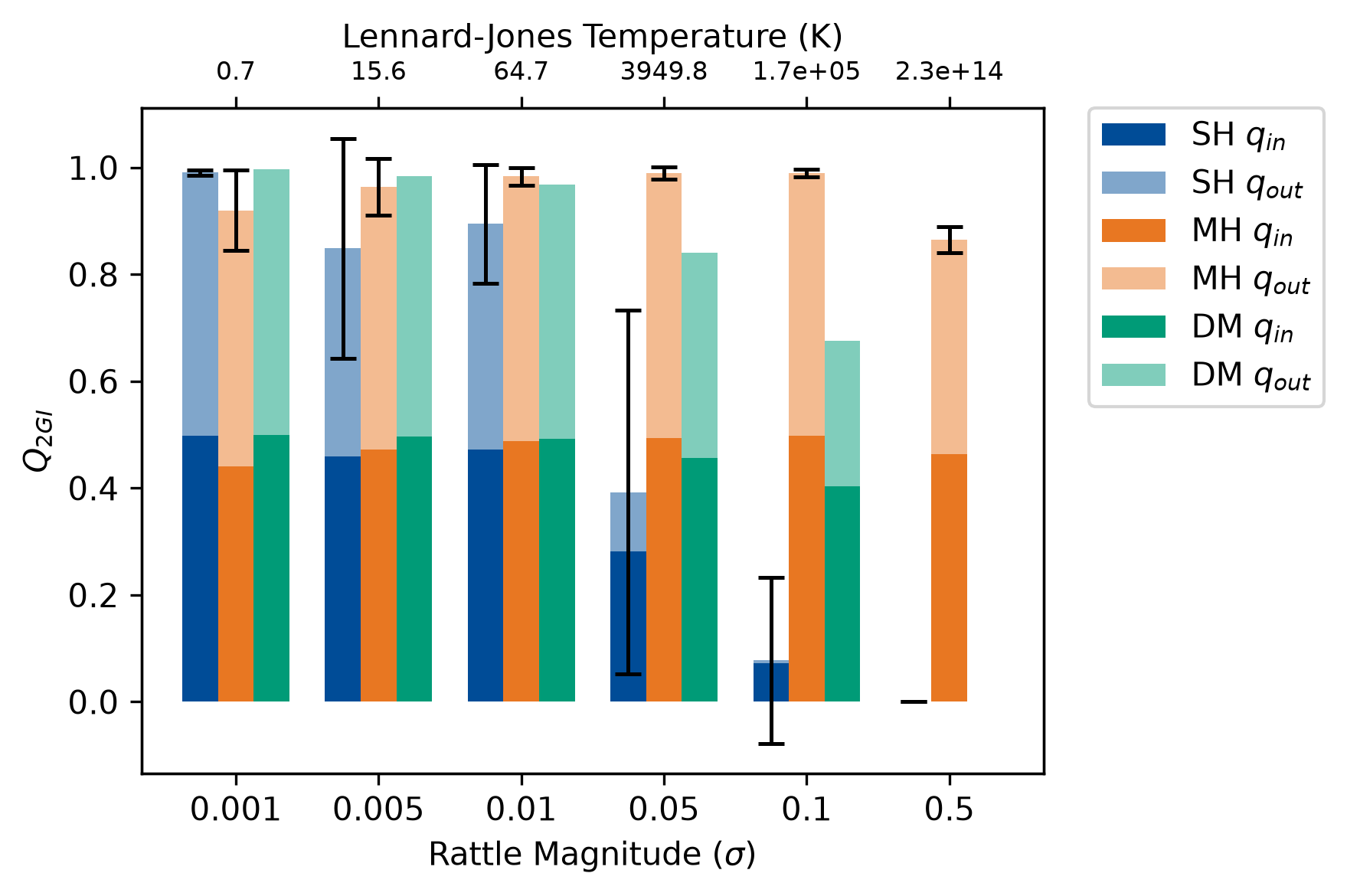}
    \caption{\(Q_{\text{2GI}}\) of the SH, MH, and DM DDAs for the three-particle case (LJ cluster size 2) with the ADV descriptor, split into \(q_{\text{in}}\) (dark) and \(q_{\text{out}}\) (light), for different rattle magnitudes \(\sigma\). The top axis gives the LJ temperature of each \(\sigma\) (equation~\ref{eq:std_dev_to_t}). Error bars are the standard deviation over 5 scale-factor seeds of the hashing methods.}
    \label{fig:2gi_adv_size2}
\end{figure}

\begin{figure}[H]
    \centering
    \begin{subfigure}{0.52\linewidth}
        \includegraphics[width=\linewidth]{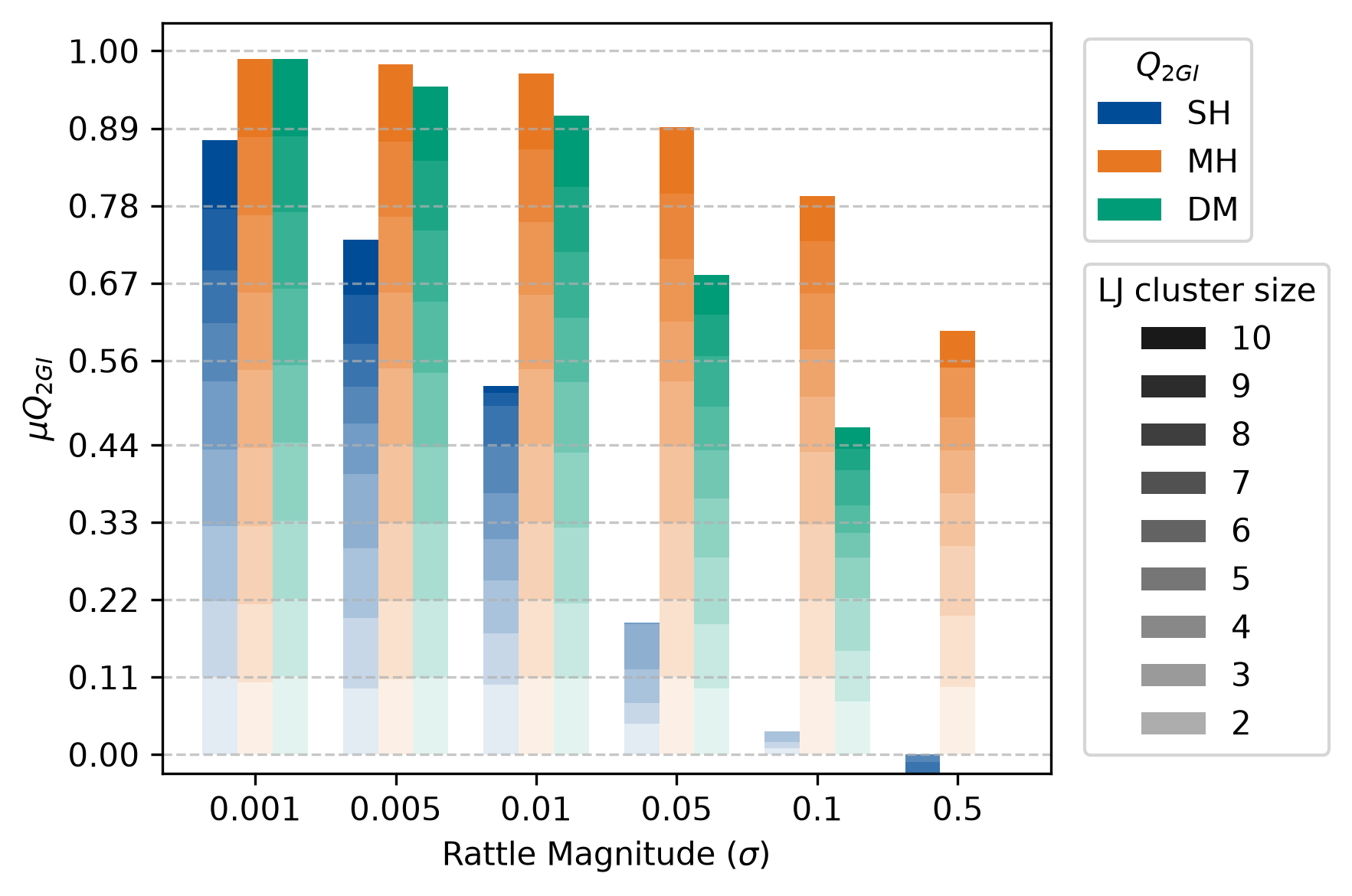}
        \caption{ADV}
    \end{subfigure}
    \begin{subfigure}{0.52\linewidth}
        \includegraphics[width=\linewidth]{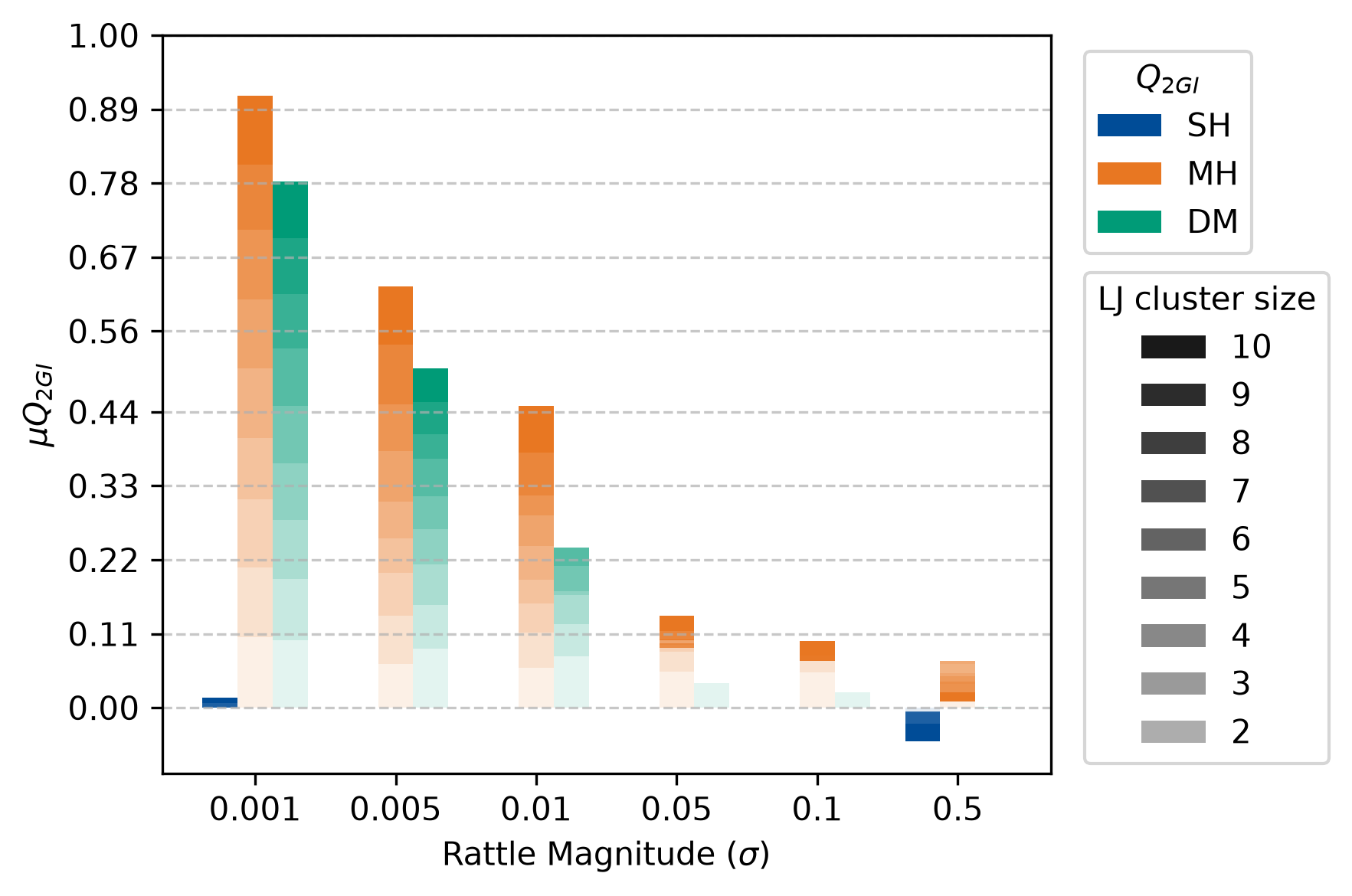}
        \caption{MBTR}
    \end{subfigure}
    \begin{subfigure}{0.52\linewidth}
        \includegraphics[width=\linewidth]{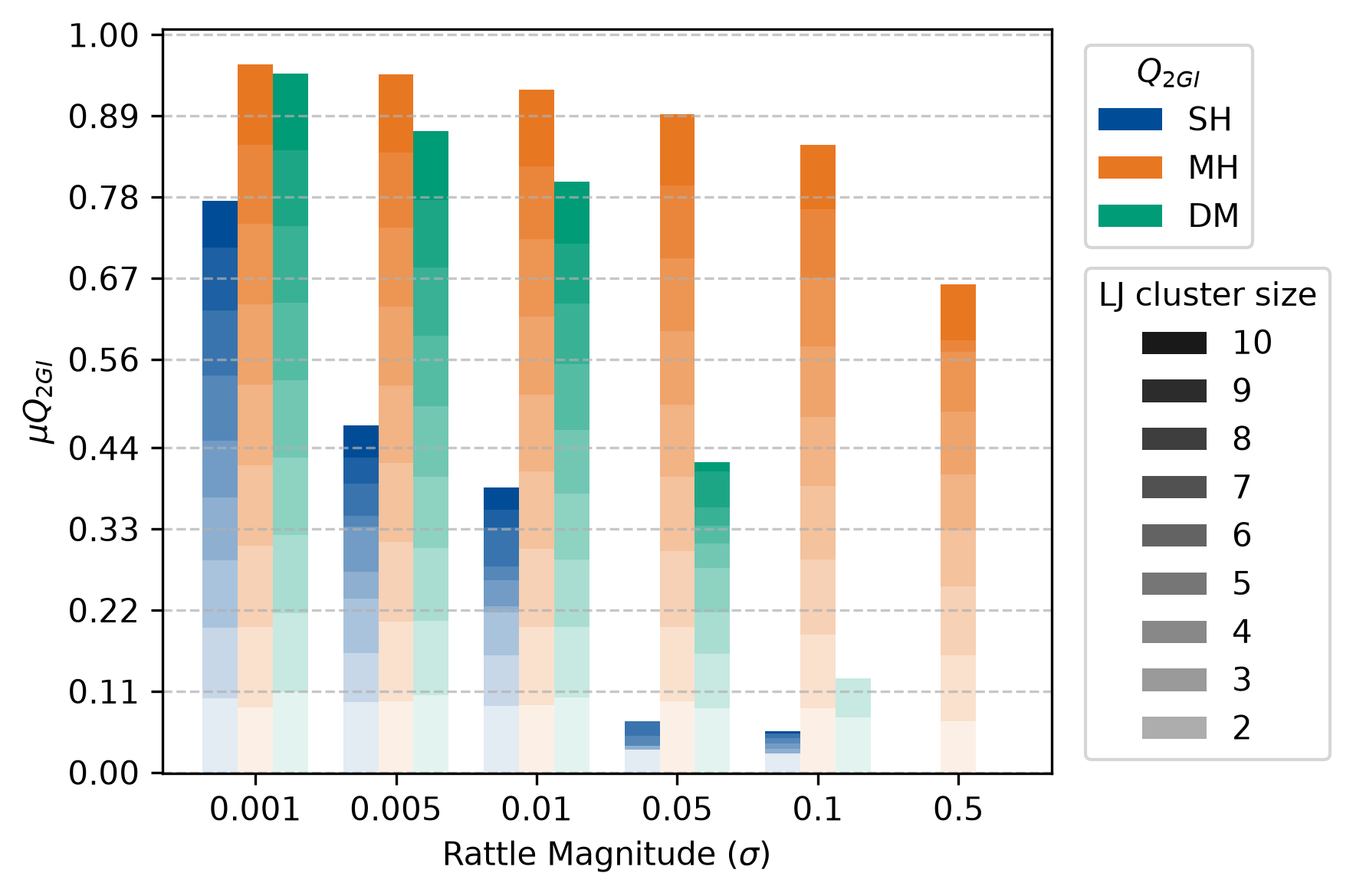}
        \caption{\textsc{GlobalSOAP}}
    \end{subfigure}
    \caption{\(\mu Q_{\text{2GI}}^{10}\) (equation~\ref{eq:mu_q2gi}) of the SH, MH, and DM DDAs for LJ clusters 2 to 10, split into the contribution of each cluster size (color intensity increasing with cluster size), for each global descriptor. The horizontal grid marks where each size's contribution would end if every \(Q_{\text{2GI}}\) were 1.}
    \label{fig:2gi_cumulative}
\end{figure}

Figure~\ref{fig:2gi_adv_size2} shows \(q_{\text{in}}\) and \(q_{\text{out}}\) for the three-particle case with the ADV descriptor. Figure~\ref{fig:2gi_cumulative} shows the contribution of each LJ cluster size to \(\mu Q_{\text{2GI}}^{10}\) for each global descriptor; the averages are shown in figure~3 of the main text.

For the simplest case, with the ADV descriptor, all methods perform well up to \(\sigma=0.01\); beyond this point SH declines significantly. MH keeps a high score even at levels of structural noise far beyond what users would typically want, while DM declines from \(\sigma=0.05\). For context, the top axis of figure~\ref{fig:2gi_adv_size2} gives the temperature associated with each \(\sigma\), estimated from the standard deviation of the LJ potential energy (section~\ref{sec:temp_e_dataset}). For SH at \(\sigma>0.01\), \(q_{\text{in}}\) dominates: the algorithm correctly predicts that the structures inside the tolerance radii are duplicates, but it also incorrectly predicts that many structures outside them are duplicates. At \(\sigma=0.5\) it is unable to find any unique structures at all and every interpolated structure is considered a duplicate of one of the two key structures. The error bars of SH are in most cases significantly larger than those of MH. A single hash is very sensitive to how the vector was rounded, so slightly different scale factors lead to a very different matching profile. Using many hashes mitigates this sensitivity, which is reflected in the smaller error bars of MH.

All bars decrease with increasing \(\sigma\), and SH performs the worst across all rattle magnitudes. MH and DM are similar at small \(\sigma\); at large \(\sigma\), MH can outperform DM. The two do not measure distance in exactly the same way: DM uses the Euclidean distance between two global descriptors directly, whereas MH approximates it through the fraction of shared hashes (section~\ref{sec:mh_convergence}), which may separate the two key structures more strongly than the Euclidean distance does.


\section{LJ38 Cluster Recovery}\label{sec:lj38_si}
In real applications the data rarely has a uniform distribution of similarity. For example, a global optimization search for the lowest-energy minima may return several structures that are essentially the same, with very small differences in the atomic positions, while the differences between distinct minima vary significantly. This benchmark tests how well a DDA performs in this scenario under controlled conditions. The 38-atom LJ cluster has known distinct minima and serves as an ideal, quick-to-evaluate dataset.

\subsection{Method}
\begin{enumerate}
    \item \textbf{Reference structures.} We take the 100 lowest-energy LJ38 minima.
    \item \textbf{Tolerance.} For each DDA and global descriptor we find the largest tolerance at which all 100 original minima are still unique, with the binary search of algorithm~\ref{alg:binary_search} (30 steps). This ceiling (table~\ref{tab:lj38_tolerances}) gives each DDA a comparable tolerance; tolerances are not shared between DDAs because they mean different things for each.
    \item \textbf{Reference dataset.} We remove 10 of the 100 minima at random; the remaining 90 form the reference dataset.
    \item \textbf{Perturbed structures.} For each rattle standard deviation \(\sigma\) of 0.001, 0.002, 0.005, 0.01, 0.02, 0.03, 0.04, and 0.05 (LJ reduced units) we create 20 rattled copies of every one of the 100 minima, 2000 structures in total.
    \item \textbf{Classification.} Each perturbed structure is checked against the reference dataset (it is not added). If its original structure is in the reference dataset, a duplicate assignment is a true positive (TP) and a unique assignment a false negative (FN). If its original structure was removed, a duplicate assignment is a false positive (FP) and a unique assignment a true negative (TN).
\end{enumerate}
For MH the ceiling is found by deduplicating the 100 minima, so each query uses the same rule: the query is a duplicate if it would not be kept as unique were it appended to the reference dataset (section~\ref{sec:ddas_sbs}). For DM and SH this is the same as an ordinary duplicate check.

We derive the overall score as the number of `true' predictions divided by the total number of predictions,
\begin{gather}\label{eq:q_lj38}
    Q_{\text{LJ38}} = \frac{N_\text{TP} + N_\text{TN}}{N},
\end{gather}
where \(N\) is the number of perturbed structures tested and \(N_\text{TP}\) and \(N_\text{TN}\) are the numbers of true positives and true negatives.

\begin{table}[H]
\centering
\caption{Tolerance ceiling of each DDA and global descriptor in the LJ38 benchmark: the largest tolerance at which all 100 original minima are unique.}
\label{tab:lj38_tolerances}
\begin{tabular}{lccc}
\hline
Global descriptor & SH & MH & DM \\
\hline
ADV & 0.0398 & 0.0961 & 0.0585 \\
MBTR & 0.00830 & 0.0115 & 0.00255 \\
\textsc{GlobalSOAP} & 0.000680 & 0.000993 & 0.000899 \\
\hline
\end{tabular}
\end{table}

\subsection{Results}
\begin{figure}[H]
    \centering
    \includegraphics[width=0.5\linewidth]{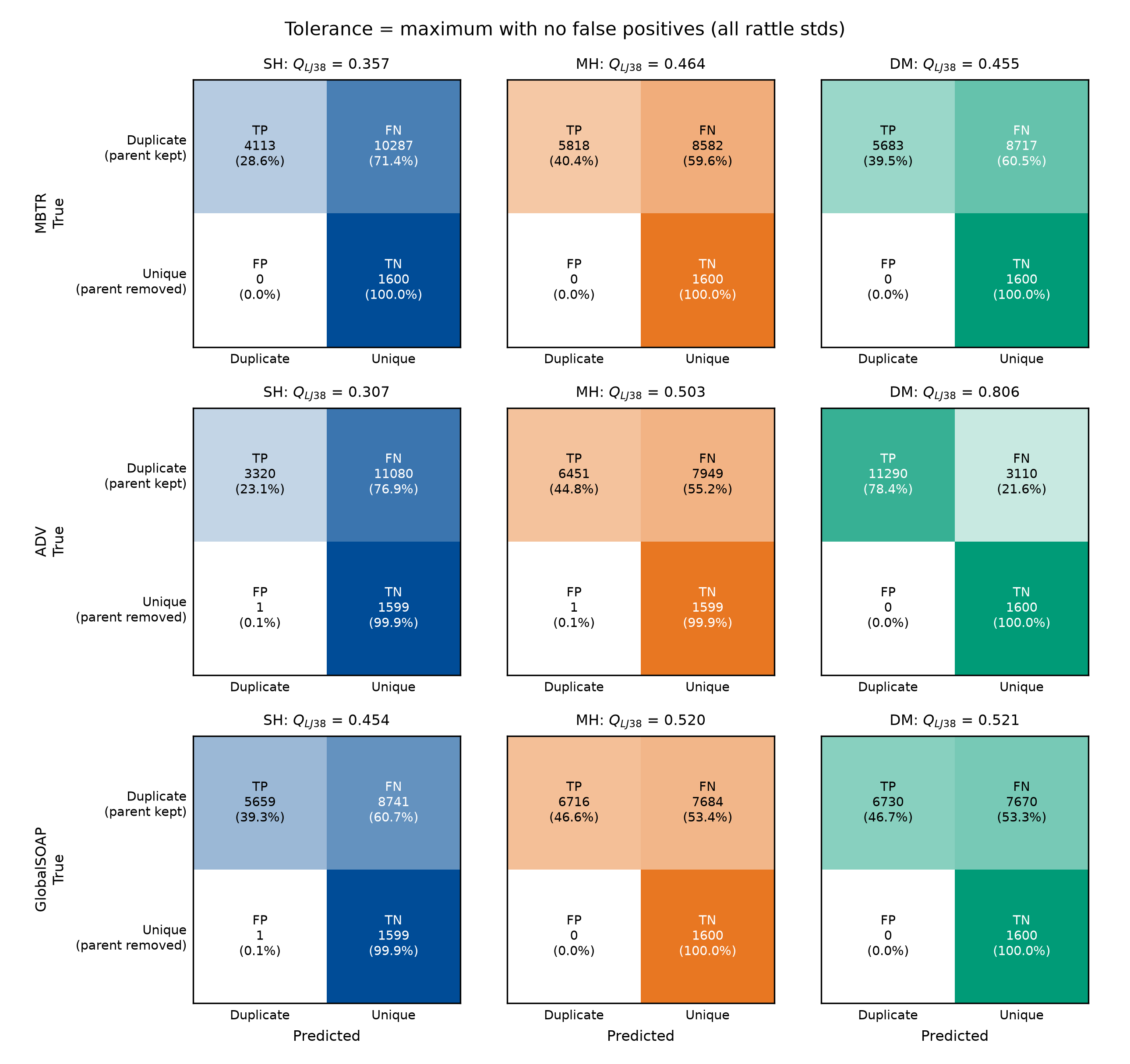}
    \caption{Confusion matrices for the LJ38 dataset, with each DDA at its own maximum tolerance (the largest tolerance that keeps all 100 original structures unique).}
    \label{fig:lj38_confusion}
\end{figure}

\begin{figure}[H]
    \centering
    \includegraphics[width=0.5\linewidth]{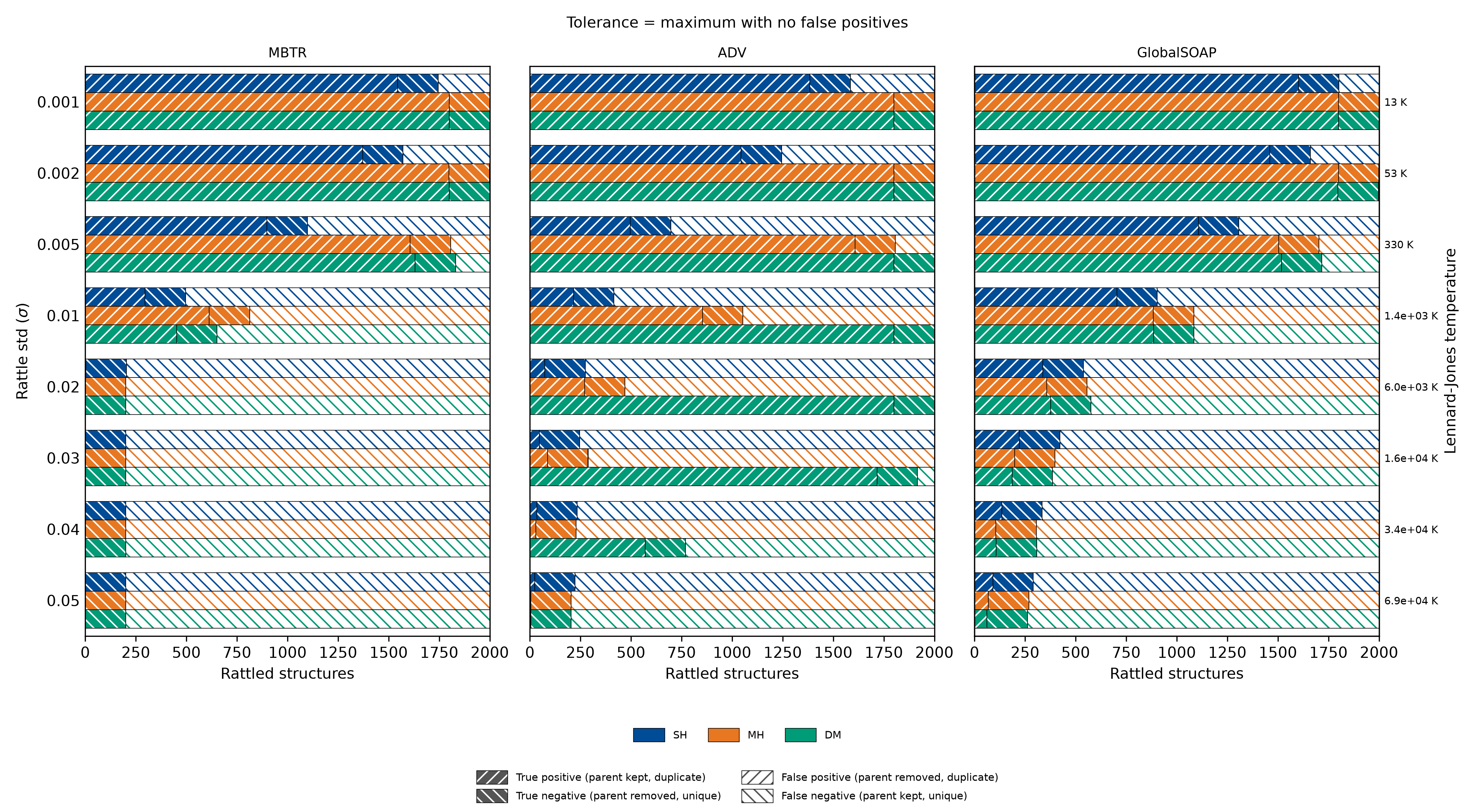}
    \caption{Bar chart for the LJ38 dataset, with each DDA at its own maximum tolerance (the largest tolerance that keeps all 100 original structures unique).}
    \label{fig:lj38_bars}
\end{figure}

All methods recover essentially every true negative: perturbed structures whose original was removed are reported as unique (3 false positives in 144{,}000 queries: 2 with ADV and 1 with \textsc{GlobalSOAP}). This is why \(Q_{\text{LJ38}}\) never drops below 0.1, the fraction of queries derived from the removed structures. The errors are almost entirely false negatives (figures~\ref{fig:lj38_confusion} and \ref{fig:lj38_bars}): with too much noise a DDA fails to recognize a perturbed structure, rather than matching it to the wrong minimum.

For the MBTR and \textsc{GlobalSOAP} descriptors, DM and MH are essentially equivalent in performance (figure~4 of the main text). Both correctly classify all structures at the two smallest rattles, while SH is less consistent even at the smallest rattles. ADV shows the largest differences between the DDAs: DM proves very resilient to rattles in this representation, classifying every structure correctly up to \(\sigma=0.02\), whereas MH declines from \(\sigma=0.005\), more in line with the other descriptors. ADV contains the full set of interatomic distances, so the Euclidean distance between ADVs can differentiate structures over a larger range of similarity for a given tolerance. MBTR and \textsc{GlobalSOAP} are averages of local environments and have a smaller spread in their values. SH with ADV is the worst-performing combination. Regardless, for small perturbations, typical of structures one would wish to cluster together, MH is comparable to DM.

\section{C-VII Supplementary Timings}\label{sec:cvii_si}
Table~\ref{tab:cvii_sweep_timings} gives the time taken by each global descriptor and DDA combination to run the tolerance probe on the C-VII dataset (c.f. section~4.1). Each run first searches for the tolerance at which fewer than 5\% of the 11,371 structures remain unique, then evaluates 30 tolerances from 0.01 to 1 times that value. The global descriptors were computed beforehand, so these times cover only the DDA. Table~\ref{tab:cvii_gd_timings} gives the time taken to compute each global descriptor, for the 500 rattled structures used to tune the tolerance and for the 11,371 structures of the probe. Computing the MBTR global descriptor takes far longer than any tolerance probe.

\begin{table}[H]
\centering
\caption{Wall-clock time of the C-VII tolerance probe over 11,371 structures for each global descriptor and DDA (SH, MH, DM). Times are for a single process on one workstation (Intel Xeon Platinum 8360Y), with the global descriptors precomputed.}\label{tab:cvii_sweep_timings}
\setlength{\extrarowheight}{4pt}
\begin{tabular}{l c c c}
\hline
Global descriptor & SH (s) & MH (s) & DM (s) \\
\hline
ADV & 0.3 & 23.5 & 63.5 \\
MBTR & 0.3 & 21.5 & 53.9 \\
\textsc{GlobalSOAP} & 0.2 & 19.9 & 51.7 \\
\hline
\end{tabular}
\end{table}

\begin{table}[H]
\centering
\caption{Wall-clock time to compute each 128-dimensional global descriptor for the C-VII dataset: the 500 rattled structures used for tolerance tuning and the 11,371 structures of the tolerance probe. Times are for a single process on one workstation (Intel Xeon Platinum 8360Y).}\label{tab:cvii_gd_timings}
\setlength{\extrarowheight}{4pt}
\begin{tabular}{l c c c}
\hline
Global descriptor & Tuning set (500) & Probe set (11,371) & Total \\
\hline
ADV & \(<\)1 s & 10 s & 10 s \\
MBTR & 20 min & 6.2 h & 6.5 h \\
\textsc{GlobalSOAP} & 6 s & 2 min & 2 min \\
\hline
\end{tabular}
\end{table}

\section{Large-Scale Timings and MH-hybrid}\label{sec:big_hash}
\subsection{MH-hybrid}
MH keeps \(N\) hash tables in RAM, one per scale factor. Each table is a sorted array of 64-bit hashes, so a dataset costs \(8N\) bytes per vector (1.6 kB for \(N=200\)) plus a small count per vector. RAM therefore grows linearly with the dataset size: with \(N=200\) and 32 GB of RAM, MH can hold about 18.8 million vectors.

MH-hybrid keeps the same tables on disk instead, as an index of sorted, memory-mapped segment files, one set per scale factor. Only a small amount is held in RAM:
\begin{itemize}
    \item for each segment, a fence: the first hash of each page of the file, so that looking up a hash reads a single page from disk;
    \item the hashes added since the index was last saved, kept as sorted arrays.
\end{itemize}
When enough new hashes accumulate, they are saved as a new segment per scale factor. Segments are merged geometrically, so their number grows only logarithmically with the dataset size. A look-up is a binary search within each segment, so its cost grows logarithmically with the dataset size instead of staying constant. Recently read pages stay in the operating system's page cache, so repeated look-ups are served from RAM as long as the index fits in the memory available. The per-vector counts are appended to a file on disk. The index is only ever written to new files and committed atomically, so it can be reopened and extended later.

\subsection{Benchmark}
We compare MH and MH-hybrid with \(N=200\), 128-dimensional vectors, and a tolerance of 0.01. The vectors are uniform random numbers, which are essentially all unique, and are regenerated on demand rather than stored, so they take no memory. Each variant runs in its own process under the same hard memory limit of 32 GB (page cache included, no swap). A process that exceeds the limit is killed by the operating system, and we record the dataset size at which this happens. Each variant first builds a dataset of 16 million vectors and then grows it in steps of 250{,}000 vectors up to 30 million. At each step we record the median time of 500 single additions (a duplicate check followed by adding the vector), the average time per vector of adding the whole step in bulk (including saving the index), and the RAM and storage used.

\begin{figure}[H]
    \centering
    \includegraphics[width=0.95\linewidth]{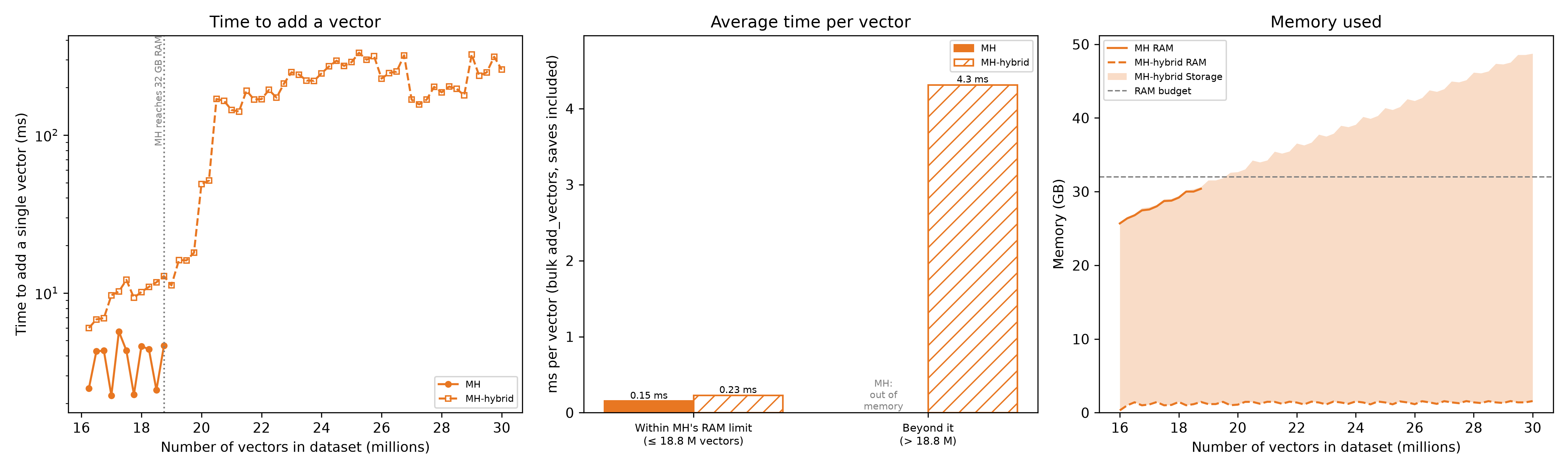}
    \caption{MH (hash tables in RAM) and MH-hybrid (hash tables in an on-disk index) with \(N=200\) under the same 32 GB memory limit. (left) Median time to add a single vector against the number of vectors in the dataset; the dotted line marks where MH runs out of RAM. (middle) Average time per vector when adding vectors in bulk (index saves included), within and beyond MH's RAM limit. (right) RAM used by MH and MH-hybrid, and MH-hybrid's storage on disk; the dashed line is the RAM budget.}
    \label{fig:big_hash_si}
\end{figure}

MH runs out of memory just below 19 million vectors (figure~\ref{fig:big_hash_si}). Within that limit, adding a vector in bulk takes 0.15 ms with MH and 0.23 ms with MH-hybrid, and single additions take a few milliseconds with MH and 6 to 12 ms with MH-hybrid. MH-hybrid's RAM remains around 1.5 GB even at 30 million vectors, while its storage grows in line with the RAM of standard MH, to 48 GB at 30 million vectors. There is a large jump in the time to add a vector to MH-hybrid at around 20 million vectors. This is where the index outgrows the 32 GB budget, so it no longer fits in the page cache and look-ups must read from disk. Beyond this point single additions take 100 to 300 ms and bulk additions 4.3 ms per vector, but MH-hybrid continues to work where MH cannot.

\bibstyle{achemso}
\section{Methane Hash Graph and Boltzmann-Weighted Walks}\label{sec:methane_graph_si}
Here we describe how we build the graph of methane structures from their MH hashes and how we explore it (figure~10 of the main text). Neither step evaluates any energies: the graph uses only the hashes of the ADV global descriptors, and the walks use only the energies already stored in the dataset.

\subsection{Hashes and Buckets}

Each structure is represented by its 64-dimensional ADV (table~\ref{tab:gd_settings}) and then by a vector of \(N=200\) hashes. Each hash identifies a `bucket': the grid cell of side \(t\) (the tolerance) that the scaled descriptor falls into. The fraction of buckets two structures share, \(\nu_{ij}/N\), is a measure of how close they are.

To construct a graph of the full dataset, we use a much looser tolerance than when searching for holes in the dataset (1 instead of 0.19). This spreads the shared buckets over more pairs of structures instead of clustering them tightly. With this looser tolerance, however, many structures share all their buckets (\(\nu_{ij}/N=1\)). To separate them further, we split crowded buckets adaptively, separately in each of the \(N\) hash tables. Any bucket containing more than 200 structures is rehashed at half the tolerance, which divides it into sub-cells. We repeat this, halving the tolerance each time, up to 16 times or until no bucket holds more than 200 structures. Dense regions of the graph are therefore resolved more finely than sparse ones, while buckets with at most 200 structures, and so the connections in sparse regions, are unchanged.

\subsection{Building the Graph}

We construct our graph by connecting structures with an edge if they share at least 10 buckets out of 200. This can be done efficiently by sorting each of the \(N\) hash tables and counting the number of times each pair of structures appears in the same bucket.
\subsection{Explored Region, Start Point and Target}

For the exploration we prune the graph to only include nodes that have 5 or more edges (5-core). THis is done repeatedly to remove dead ends and weakly attached structures that the exploration can get stuck in. This process leaves 6,071,625 structures. The chosen start and end structures are within this sub-graph. THe start structure lies approximately 0.6~eV above the end structure which is the lowest-energy structure in the dataset.

\subsection{Transition Rule}
A walker at structure \(i\) moves to a neighbor \(j\) with probability
\begin{equation}
    P(i \to j) = \frac{w_{ij}}{\sum_{k \in \mathcal{N}(i)} w_{ik}}, \qquad
    w_{ij} = \exp\left(-\frac{\max(0, E_j - E_i) + \alpha\,(1 - \nu_{ij}/N)}{k_B T}\right),
    \label{eq:walk_transition}
\end{equation}
where \(\mathcal{N}(i)\) are the neighbors of \(i\) in the core. The first term penalizes uphill moves, as in the Metropolis criterion, and the second penalizes moves between dissimilar structures, so that the walker prefers small structural changes. We use \(k_B T = 0.025\)~eV (about 290~K) and \(\alpha = 0.1\)~eV. With these values, a move between structures that share only the minimum of 10 hashes costs \(0.095\)~eV more than a move between identical hash vectors, comparable to an uphill step of the same size. The target is absorbing: a walker stops when it reaches it.

The walk is a discrete-time, absorbing Markov chain on the graph, but it is not a Markov chain Monte Carlo sampler or a kinetic model. Moves are chosen among the neighbors in proportion to \(w_{ij}\), without a rejection step. The normalization \(\sum_k w_{ik}\) differs between structures and the dissimilarity term is included, so the chain does not satisfy detailed balance with respect to \(\exp(-E/k_BT)\), and its stationary distribution is not the Boltzmann distribution. All downhill moves have the same energy weight, whatever their size. Steps have no physical time and the edges connect structurally similar structures, not known transitions on the potential energy surface. We therefore use the walks as a heuristic for exploring the graph and for finding plausible low-energy routes, not to estimate rates.

\subsection{Most Probable Path}
\begin{figure}[H]
    \centering
    \includegraphics[width=1\linewidth]{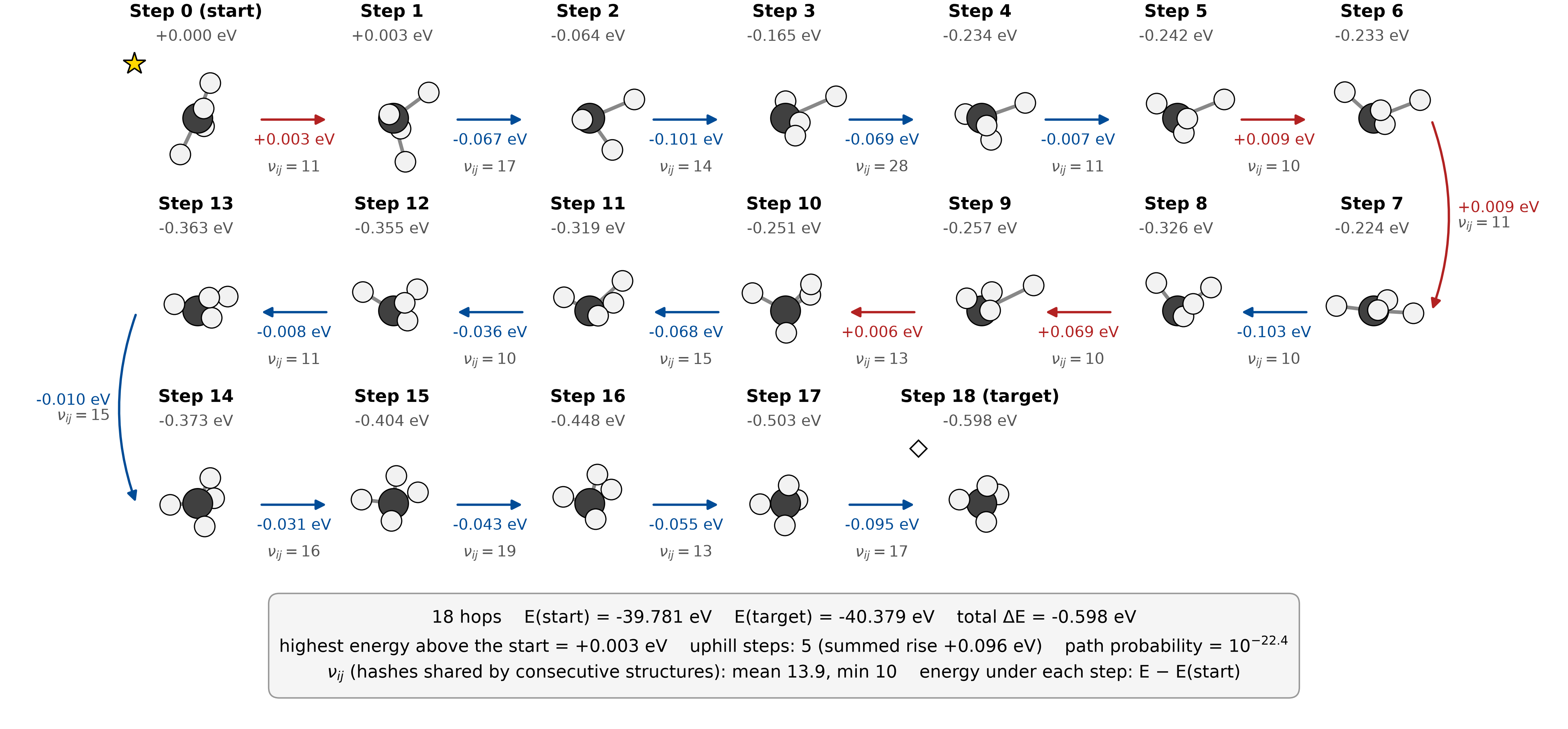}
    \caption{The structures along the `Boltzmann most probable' path from the start point (star) to the target (diamond). The arrows give the energy change of each move (red uphill, blue downhill) and \(\nu_{ij}\), the number of hashes, out of \(N=200\), that the two structures share. The box lists the path's key values: number of hops, start and target energies, total energy change, highest energy above the start point, the uphill steps and their summed rise, the path probability \(\prod_k P(i_{k-1} \to i_k)\) and the mean and minimum \(\nu_{ij}\).}
    \label{fig:methane_most_probable_structures}
\end{figure}

The probability of a route \(i_0 \to i_1 \to \dots \to i_K\) is \(\prod_{k} P(i_{k-1} \to i_k)\). The single most probable route from the start point to the target therefore minimizes \(\sum_k -\log P(i_{k-1} \to i_k)\), and we find it with Dijkstra's algorithm on the directed graph with edge costs \(-\log P(i \to j)\). This is the `Boltzmann most probable' path of figure~10 of the main text. Figure~\ref{fig:methane_most_probable_structures} shows every structure along this path.

\subsection{Sampled Walks}
We start 200 walkers at the start point, each for at most \(10^6\) moves, and all 200 reach the target. A raw walk revisits the same structures many times, typically moving back and forth within a low-energy region before leaving it, so we erase the loops from each walk as it goes (algorithm~\ref{alg:loop_erased_walk}): whenever the walker returns to a structure already on its current path, the path is cut back to that structure. The result is the route each walker eventually took, with no structure visited twice. For the energy panel of figure~10, each loop-erased route's energy profile is linearly interpolated onto 101 evenly spaced points of the path fraction (0 at the start point, 1 at the target), and we show the median over the walkers at each point.

Loop erasure keeps where the walkers went but not how long they took: the erased loops are where the walkers spent most of their moves, and uphill steps inside an erased loop no longer appear in the profile. The plotted profiles can therefore look smoother than the raw walks.

\begin{algorithm}[H]
\caption{Loop-erased Boltzmann-weighted walk from the start point \(a\) to the target \(b\)}\label{alg:loop_erased_walk}
\begin{algorithmic}[1]
\State Path \(\gamma \gets (a)\); current structure \(i \gets a\)
\For{step \(= 1\) to \(10^6\)}
    \State Draw a neighbor \(j\) of \(i\) with probability \(P(i \to j)\) (equation~\ref{eq:walk_transition})
    \If{\(j\) is already in \(\gamma\)}
        \State Remove every structure after \(j\) from \(\gamma\) \Comment{erase the loop}
    \Else
        \State Append \(j\) to \(\gamma\)
    \EndIf
    \State \(i \gets j\)
    \If{\(i = b\)}
        \State \Return \(\gamma\) \Comment{arrived}
    \EndIf
\EndFor
\State \Return no route \Comment{did not arrive within \(10^6\) moves}
\end{algorithmic}
\end{algorithm}


\bibliography{references}